\pdfoutput=1
\documentclass[letterpaper]{article}

\usepackage[T1]{fontenc}

\usepackage{geometry}
\usepackage{setspace}

\usepackage[colorlinks = true, citecolor = blue, linkcolor = blue,
            urlcolor = blue]{hyperref}
\usepackage[style = chem-acs]{biblatex}
\usepackage{caption}
\usepackage{graphicx}
\graphicspath{{figures/}}
\usepackage{float}
\floatstyle{plaintop}
\restylefloat{table}
\floatstyle{plain}
\newfloat{scheme}{htbp}{los}
\floatname{scheme}{Scheme}
\floatname{chart}{Chart}
\newfloat{graph}{htbp}{loh}

\usepackage{chemformula} 
\usepackage[version = 4]{mhchem} 
\usepackage{amsmath}
\usepackage{amssymb}
\usepackage{multirow}

\usepackage{authblk}
\author[1]{Daiki Koge}
\affil[1]{Department of Natural Science, Graduate School of Integrated Arts
  and Sciences, Niigata University, 8050 Ikarashi 2-no-cho, Nishi-ku, Niigata
  950-2181, Japan}

\title{Property-Aware Molecular Representation Learning for Inverse Molecular Design via Conditional Diffusion Prior VAEs}
\date{*Email: daiki-ko@ie.niigata-u.ac.jp}

\begin{document}

\maketitle

\begin{abstract}
Inverse molecular design using molecular generative models aims to generate molecular structures 
with desired molecular properties. Although existing molecular generative models 
through latent representation incorporate target property information into conditional generation, 
the effectiveness of incorporating the target property into latent representation learning remains largely unexplored. 
Here, we investigate the effectiveness of property-aware molecular latent representation learning 
for inverse molecular design by introducing a Conditional Diffusion Prior Variational Autoencoder (CDP-VAE). 
CDP-VAE replaces the conventional Gaussian prior with a property-conditioned diffusion prior 
and jointly optimizes the encoder, decoder, and conditional prior, 
thereby encouraging the latent representations to capture property-relevant information about molecular structures.
Through comparisons with conventional conditional generative models and ablation models across six physicochemical and bioactivity-related properties, 
we demonstrate that CDP-VAE improves both conditional generation accuracy and distributional similarity to the test set. 
Furthermore, probing analyses using Gaussian process regression show that the target property varies more smoothly across the latent space learned by CDP-VAE than across those learned without target property information. 
These findings highlight the importance of explicitly incorporating target property information into latent representation learning and provide insights into the design of molecular representations for conditional molecular generation.
\end{abstract}

\section*{Keywords}

Inverse molecular design, Molecular representation learning, Conditional
molecular generation, Conditional Diffusion prior VAE

\section{Introduction}

Inverse molecular design using molecular generative models aims to generate molecular structures 
with desired physical properties or biological activities. \cite{SanchezLengeling2018,GomezBombarelli2018} 
In contrast to the forward problem of predicting molecular properties from given molecular structures, as in
the conventional enumerate-and-screen workflow of virtual screening,
the inverse problem seeks molecular structures that satisfy specified property requirements.
The drug-like chemical space is estimated to contain on the order of $10^{23}$ molecules, \cite{Polishchuk2013}
making exhaustive enumeration impractical.
Molecular generative models can substantially narrow the search space by generating candidate molecules with desired properties.

To accelerate drug discovery and materials design,
molecular generative models are expected to provide promising candidate molecules for subsequent experimental
or computational evaluation. \cite{Schneider2020}
For this purpose, conditional molecular generative models should satisfy two requirements.
First, the property values of the generated molecules should be close to the specified target values.
Second, the generated molecules should be chemically realistic and structurally diverse
to provide a broad range of candidates for subsequent screening.
A model that satisfies only one of these requirements is of limited practical value.
For example, a model suffering from mode collapse may achieve low property errors
by repeatedly generating structurally similar molecules.

Variational autoencoders (VAEs) \cite{Kingma2014VAE} have been widely adopted for this purpose 
because they allow molecules to be generated through exploration of a continuous latent space. \cite{GomezBombarelli2018,Jin2018}
A VAE consists of an encoder that maps molecular structures into low-dimensional latent vectors (latent representations) 
and a decoder that reconstructs molecular structures from these vectors.
Conditional VAEs (CVAEs) \cite{Kingma2014SSL,Sohn2015} extend this framework 
by incorporating target property values as additional inputs to both the encoder and decoder, 
enabling conditional molecular generation. \cite{Lim2018} 
During generation, the decoder receives both a latent vector and the specified target property value $y$,
allowing CVAEs to explicitly model the conditional distribution over molecular structures given the property value $y$
and to sample molecular structures from it.

Beyond the VAE family, various molecular generative models that operate directly in molecular representation spaces
have been developed for conditional molecular generation.
These include autoregressive models that sequentially generate string-based molecular representations,
such as simplified molecular-input line-entry system (SMILES)-based recurrent neural networks \cite{Segler2018}
and Transformer-based models \cite{Vaswani2017} including MolGPT \cite{Bagal2022} and Regression Transformer. \cite{Born2023}
Diffusion-based generative models have also attracted considerable attention.
Denoising diffusion probabilistic models (DDPMs) \cite{SohlDickstein2015,Ho2020} 
have been extended to molecular structures, including equivariant diffusion models (EDMs) \cite{Hoogeboom2022}
for 3D molecular generation, EEGSDE \cite{Bao2023} for property-guided generation,
and DiGress \cite{Vignac2023} for molecular graph generation. 
Diffusion models have also been applied to structure-based drug design by conditioning generation on protein binding pockets. \cite{Guan2023}

Latent diffusion models (LDMs) \cite{Rombach2022,Vahdat2021} combine the advantages of continuous latent representations
learned by encoder--decoder models such as VAEs
with the flexible distribution modeling capabilities of diffusion models
and have recently been applied to inverse molecular design.
LDM-based molecular generative models typically employ a two-stage training procedure.
First, an autoencoder is trained to map molecular structures into continuous latent vectors. 
Subsequently, a property-conditioned diffusion model is trained in the fixed latent space, 
and molecules are generated by sampling latent vectors through the conditional reverse diffusion process 
and decoding them into molecular structures.
Promising results have been reported for conditional molecular generation with this approach. \cite{Wang2024,Xu2023,Bian2024,Kaufman2024}
Recent studies have also investigated strategies for improving molecular latent representations
to enhance conditional generation performance.
LDMol \cite{Chang2025} identifies the design of the latent space as a key factor in the performance of an LDM,
and builds a structurally informative latent space by contrastive learning,
achieving better text-conditioned generation performance than autoregressive baselines.
ADiT \cite{Joshi2025} leverages large-scale datasets of small molecules and crystals
to learn a unified latent representation across these two modalities,
and thereby outperforms generative models trained on a single modality.
LDM-3DG \cite{You2024} demonstrates that regularizing molecular latent representations
through graph self-supervised learning improves out-of-distribution conditional molecular generation.
These studies suggest that the quality of learned molecular latent representations
plays an important role in the conditional generation performance of LDMs.

Existing molecular generative models incorporate target property information into conditional generation through various mechanisms.
Among latent-space molecular generative models, CVAEs directly condition the decoder on target property values,
whereas conventional LDMs perform property-conditioned diffusion in a latent space learned without target property information.
However, conditioning the generation process on target property values does not necessarily imply that
the latent representations are learned to capture target property information.
The effectiveness of property-aware latent representation learning
for conditional molecular generation therefore remains largely unexplored.
Although several studies have jointly trained a VAE and a property predictor that operates on the learned latent representations, \cite{GomezBombarelli2018,Abeer2024,Koge2021}
these studies have primarily focused on molecular optimization rather than conditional molecular generation.
Given the importance of property-aware molecular representation learning in the forward problem of molecular property prediction, \cite{Duvenaud2015,Yang2019} 
incorporating target property information into latent representation learning may also improve conditional molecular generation.

In this study, we aim to investigate the effectiveness of property-aware molecular representation learning 
for inverse molecular design, rather than to establish a state-of-the-art
generative model.
To this end, we propose the Conditional Diffusion Prior VAE (CDP-VAE), 
a molecular generative model that integrates property-aware latent representation
learning and conditional molecular generation into a unified framework. 
CDP-VAE replaces the fixed Gaussian prior of a VAE with a property-conditioned
diffusion prior.
The generative process of CDP-VAE follows a Markov chain from the target
property value through a latent vector to a molecular structure, such that the
molecular structure depends on the target property value only through the
latent vector. This formulation encourages the model to learn latent representations
that capture the relationship between molecular properties and structures.

To investigate the effectiveness of property-aware latent representation
learning, we compare CDP-VAE with two baseline models (CVAE and LDM) and two
ablation models employing unconditional diffusion priors (DP-VAE and DP-CVAE)
across six physicochemical and bioactivity-related properties.
We evaluate conditional molecular generation performance in terms of both
generation accuracy and distributional similarity. Generation accuracy is
measured by the mean absolute error (MAE) between the specified target
property values and the property values of the generated molecules, whereas
distributional similarity between the generated molecules and the test set is
evaluated using the Fr\'{e}chet ChemNet Distance (FCD) \cite{Preuer2018} and
the Kullback--Leibler (KL) score. \cite{Brown2019} Furthermore, we conduct
probing analyses
using Gaussian process regression to investigate how target property
information is encoded in the learned latent representations.
The experimental results show that CDP-VAE improves both conditional
generation accuracy and distributional similarity across all six target
properties. The probing analyses also show that target property values can be
predicted more accurately from the latent representations learned by CDP-VAE
and tend to vary more smoothly in its latent space than in those learned
without target property information.
These results empirically demonstrate the effectiveness of property-aware
latent representation learning for conditional molecular generation and
provide insights into the design of molecular latent representations for
inverse molecular design.

The remainder of this paper is organized as follows. The Methods section
presents the formulation and training objective of CDP-VAE. The Experimental
Setup section describes the datasets, comparison models, training settings,
and evaluation metrics. The Results section presents the conditional molecular
generation performance and the results of the probing analyses. The Discussion
section discusses the implications of these results. Finally, the Conclusions
section summarizes the main findings and limitations of this study.

\section{Methods}

\subsection{Conditional Diffusion Prior VAE}

We consider a dataset of molecules, each paired with a target property value.
Let $\mathcal{G}$ denote a molecular graph and $y \in \mathbb{R}$ its
associated target property value. The
objective of conditional molecular generation is to model the conditional
distribution $p(\mathcal{G} \mid y)$ and generate molecular structures for a
specified target property value.

CDP-VAE formulates this conditional distribution using a latent variable
model \cite{Bishop2006} with a property-conditioned prior over the latent
space,
\begin{equation}
  p_{\theta, \psi}(\mathcal{G} \mid y)
  = \int p_{\theta}(\mathcal{G} \mid \boldsymbol{z}_0) \,
         p_{\psi}(\boldsymbol{z}_0 \mid y) \, \mathrm{d}\boldsymbol{z}_0 ,
  \label{eqn:generative-model}
\end{equation}
where $\boldsymbol{z}_0 \in \mathbb{R}^{D}$ is the molecular latent
representation, $p_{\theta}(\mathcal{G} \mid \boldsymbol{z}_0)$ is the decoder, and
$p_{\psi}(\boldsymbol{z}_0 \mid y)$ is the conditional prior.
This factorization corresponds to the Markov chain $y \to \boldsymbol{z}_0 \to
\mathcal{G}$, in which the molecular graph is conditionally independent of the
target property value given the latent vector. Consequently, the target
property value influences molecular generation exclusively through the latent
vector.

Following the framework of latent score-based generative models
(LSGMs), \cite{Vahdat2021} we model the conditional prior
$p_{\psi}(\boldsymbol{z}_0 \mid y)$ using a score-based generative process in
the latent space. Specifically, the generative process is governed by a
generative stochastic differential equation (SDE) based on the reverse-time
formulation of the variance-preserving SDE (VP-SDE), \cite{Song2021} given by
\begin{equation}
  \mathrm{d}\boldsymbol{z}_t
  = \left[ -\frac{1}{2} \beta(t) \, \boldsymbol{z}_t
      - \beta(t) \, \boldsymbol{s}_{\psi}(\boldsymbol{z}_t, t, y) \right]
      \mathrm{d}t
    + \sqrt{\beta(t)} \, \mathrm{d}\bar{\boldsymbol{w}} ,
  \label{eqn:reverse-sde}
\end{equation}
where $\beta(t)$ is the noise schedule, $\bar{\boldsymbol{w}}$ is a
reverse-time Wiener process, and
$\boldsymbol{s}_{\psi}(\boldsymbol{z}_t, t, y)$ is a learnable conditional
score model.

We refer to the continuous-time Markov process governed by
Eq.~\eqref{eqn:reverse-sde} as the conditional reverse diffusion process, and
denote its transition densities by
$p_{\psi}(\boldsymbol{z}_{t - \Delta t} \mid \boldsymbol{z}_t, y)$. The
conditional prior $p_{\psi}(\boldsymbol{z}_0 \mid y)$ is defined as the
marginal distribution at $t = 0$ obtained by integrating
Eq.~\eqref{eqn:reverse-sde} backward in time from $t = 1$ to $t = 0$,
starting from
$\boldsymbol{z}_1 \sim \mathcal{N}(\mathbf{0}, \boldsymbol{I})$. Unlike the
original LSGM, CDP-VAE conditions the score model on the target property
value, allowing the latent prior to depend on $y$.

\subsection{Evidence Lower Bound}

Direct maximization of the conditional log-likelihood in
Eq.~\eqref{eqn:generative-model} is intractable. We therefore introduce an
encoder $q_{\phi}(\boldsymbol{z}_0 \mid \mathcal{G})$, which is conditioned
solely on the molecular graph, to approximate the model posterior
$p_{\theta, \psi}(\boldsymbol{z}_0 \mid \mathcal{G}, y)$. Jensen's inequality
yields the following evidence lower bound (ELBO),
\begin{equation}
  \log p_{\theta, \psi}(\mathcal{G} \mid y)
  \ge \mathcal{L}(\mathcal{G}, y)
  := \mathbb{E}_{q_{\phi}}
     \!\left[ \log p_{\theta}(\mathcal{G} \mid \boldsymbol{z}_0) \right]
   - D_{\mathrm{KL}}\!\left( q_{\phi}(\boldsymbol{z}_0 \mid \mathcal{G})
     \,\|\, p_{\psi}(\boldsymbol{z}_0 \mid y) \right) .
  \label{eqn:elbo}
\end{equation}

Note that the encoder takes only the molecular graph as input. Thus, target
property information is incorporated into latent representation learning
through the conditional prior rather than by directly conditioning the encoder
on the target property value.

The KL divergence term in Eq.~\eqref{eqn:elbo} cannot be
evaluated analytically because the conditional diffusion prior does not have a
tractable density. We therefore decompose the KL divergence into cross-entropy
and entropy terms as follows:
\begin{equation}
  D_{\mathrm{KL}}\!\left( q_{\phi}(\boldsymbol{z}_0 \mid \mathcal{G})
    \,\|\, p_{\psi}(\boldsymbol{z}_0 \mid y) \right)
  = \underbrace{\mathbb{E}_{q_{\phi}(\boldsymbol{z}_0 \mid \mathcal{G})}
      \!\left[ -\log p_{\psi}(\boldsymbol{z}_0 \mid y) \right]}
      _{\text{cross-entropy}}
    - \mathcal{H}\!\left[ q_{\phi}(\boldsymbol{z}_0 \mid \mathcal{G}) \right] ,
  \label{eqn:kl-split}
\end{equation}
While the entropy $\mathcal{H}$ of the diagonal Gaussian encoder can be
evaluated analytically, the cross-entropy term is intractable because it
involves the density of the conditional diffusion prior. Following
LSGM, \cite{Vahdat2021} we construct a tractable training objective based on
an upper bound on the cross-entropy term. To this end, we introduce the
forward diffusion process underlying the generative SDE in
Eq.~\eqref{eqn:reverse-sde}, which is governed by the following
VP-SDE: \cite{Song2021}
\begin{equation}
  \mathrm{d}\boldsymbol{z}_t
  = -\frac{1}{2} \beta(t) \, \boldsymbol{z}_t \, \mathrm{d}t
    + \sqrt{\beta(t)} \, \mathrm{d}\boldsymbol{w} ,
  \label{eqn:forward-sde}
\end{equation}
where $\boldsymbol{w}$ is a standard Wiener process. The forward process
gradually perturbs the initial latent vector toward Gaussian noise over
$t \in [0, 1]$. Since the forward SDE is linear, the corresponding transition
kernel is Gaussian, allowing a perturbed latent vector at any time $t$ to be
sampled directly as
\begin{equation}
  \boldsymbol{z}_t = m_t \boldsymbol{z}_0 + \sigma_t \boldsymbol{\epsilon} ,
  \qquad
  \boldsymbol{\epsilon} \sim \mathcal{N}(\mathbf{0}, \boldsymbol{I}) ,
  \label{eqn:kernel}
\end{equation}
where $m_t$ and $\sigma_t$ are the mean coefficient and noise scale determined
by the noise schedule $\beta(t)$. The Gaussian transition kernel
$q(\boldsymbol{z}_t \mid \boldsymbol{z}_0)$ and its coefficients are given in
Section~\ref{app:sde-forward} of the Supporting Information.

We parameterize the conditional score model $\boldsymbol{s}_{\psi}$ through a
noise prediction network $\boldsymbol{\epsilon}_{\psi}$ as
\begin{equation}
  \boldsymbol{s}_{\psi}(\boldsymbol{z}_t, t, y)
  := -\frac{\boldsymbol{\epsilon}_{\psi}(\boldsymbol{z}_t, t, y)}{\sigma_t} .
  \label{eqn:score-param}
\end{equation}
As discussed in LSGM, \cite{Vahdat2021} the learned
score model does not necessarily coincide with the score function obtained by
applying the forward diffusion process to the conditional diffusion prior
$p_{\psi}(\boldsymbol{z}_0 \mid y)$ defined by the generative SDE in
Eq.~\eqref{eqn:reverse-sde}. Nevertheless, following
LSGM \cite{Vahdat2021} and likelihood-weighted score
matching, \cite{SongMLE2021} an upper bound on the cross-entropy term in
Eq.~\eqref{eqn:kl-split} can be formulated using the learned score model. The
theoretical relationship between the cross-entropy term and this upper bound is
described in Section~\ref{app:sde} of the
Supporting Information. For the
VP-SDE, this upper bound is approximated by the following denoising
score-matching objective,
\begin{equation}
\begin{split}
  \mathbb{E}_{q_{\phi}}\!\left[ -\log p_{\psi}(\boldsymbol{z}_0 \mid y) \right]
  &\leq \mathcal{U}_{\mathrm{CE}}(\mathcal{G}, y)
  \approx \mathcal{L}_{\mathrm{score}}(\mathcal{G}, y) \\
  &:= \mathbb{E}_{t, \boldsymbol{\epsilon}, q_{\phi}}
     \left[ \frac{\beta(t)}{2 \sigma_t^2}
       \left\| \boldsymbol{\epsilon}
         - \boldsymbol{\epsilon}_{\psi}(\boldsymbol{z}_t, t, y)
       \right\|^2 \right]
     + \frac{D}{2}\left( 1 + \log 2\pi\sigma_{t_\epsilon}^2 \right) ,
\end{split}
  \label{eqn:score}
\end{equation}
with $\boldsymbol{\epsilon} \sim \mathcal{N}(\mathbf{0}, \boldsymbol{I})$,
$\boldsymbol{z}_t$ given by Eq.~\eqref{eqn:kernel}, and the diffusion time drawn
uniformly, $t \sim \mathcal{U}(t_\epsilon, 1)$, where $t_{\epsilon} > 0$ is a
small time cutoff introduced to avoid numerical instability near $t = 0$. Here
$\mathcal{U}_{\mathrm{CE}}(\mathcal{G}, y)$ denotes the upper bound
on the cross-entropy term, and $\mathcal{L}_{\mathrm{score}}(\mathcal{G}, y)$ is
the denoising score-matching objective that approximates it. The upper bound is
theoretically formulated over the full diffusion time interval $[0, 1]$,
whereas in practice, we approximate it by truncating the integration interval
to $[t_{\epsilon}, 1]$.

\begin{figure}[t]
  \centering
  \includegraphics[width=\linewidth]{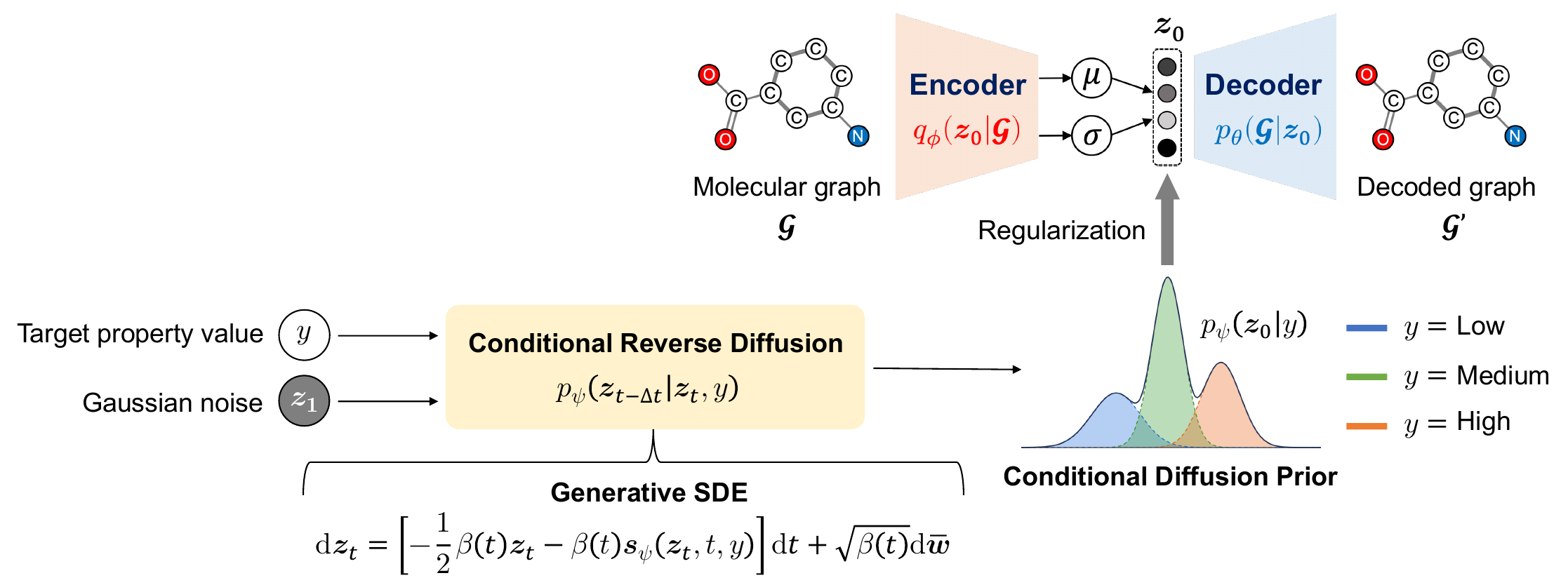}
  \caption{Overview of CDP-VAE. The encoder and decoder are jointly trained
    with a conditional diffusion prior $p_{\psi}(\boldsymbol{z}_0 \mid y)$,
    which is modeled through a conditional reverse diffusion process
    in the latent space.}
  \label{fgr:model}
\end{figure}

Figure~\ref{fgr:model} summarizes the overall architecture of CDP-VAE.

\subsection{Training}

Based on the ELBO in Eq.~\eqref{eqn:elbo} and the score-matching objective in
Eq.~\eqref{eqn:score}, we formulate the following training objective,
\begin{equation}
  \mathcal{L}_{\mathrm{train}}(\mathcal{G}, y)
  := \mathcal{L}_{\mathrm{recon}}(\mathcal{G})
    + \lambda_{\mathrm{score}} \, \mathcal{L}_{\mathrm{score}}(\mathcal{G}, y)
    - \lambda_{\mathrm{ent}} \, \mathcal{H}\!\left[
      q_{\phi}(\boldsymbol{z}_0 \mid \mathcal{G}) \right] ,
  \label{eqn:training-objective}
\end{equation}
where $\mathcal{L}_{\mathrm{recon}}(\mathcal{G}) = \mathbb{E}_{q_\phi}[-\log
p_{\theta}(\mathcal{G} \mid \boldsymbol{z}_0)]$ is the reconstruction term, and
$\lambda_{\mathrm{score}}$ and $\lambda_{\mathrm{ent}}$ control the relative
contributions of the score-matching and entropy terms, respectively. Setting
both coefficients to one recovers the unweighted ELBO-based objective with the
approximations described above. The values used are given in
Section~\ref{app:training} of the Supporting Information.

Unlike conventional LDMs, in which the autoencoder and diffusion model are
trained separately, CDP-VAE jointly optimizes the encoder, decoder, and
conditional diffusion prior. The expectation over $\boldsymbol{z}_0$ is
estimated using a single sample from
$q_{\phi}(\boldsymbol{z}_0 \mid \mathcal{G})$ via the reparameterization trick,
allowing gradients of $\mathcal{L}_{\mathrm{score}}$ to propagate into the
encoder. Consequently, the target property information incorporated into the
conditional score model influences latent representation learning.

During joint training, the encoder parameters are optimized with respect to
all three terms in Eq.~\eqref{eqn:training-objective}, which may lead to
competing optimization objectives and make it difficult to achieve a proper
balance among them. To investigate whether fixing the encoder variance
facilitates joint training, we consider both
learnable and fixed encoder variances. In the latter case, the encoder
distribution is
$q_{\phi}(\boldsymbol{z}_0 \mid \mathcal{G}) =
\mathcal{N}(\boldsymbol{z}_0 ; \boldsymbol{\mu}_{\phi}(\mathcal{G}),
\sigma_q^2 \boldsymbol{I})$, whose covariance
$\sigma_q^2 \boldsymbol{I}$ is fixed throughout training, so that the encoder
predicts only the posterior mean. Consequently, the entropy term in
Eq.~\eqref{eqn:training-objective} remains constant and does not contribute to
gradient-based optimization.

For each minibatch, we perform two optimization steps. In the first step, the
encoder, decoder, and conditional score model are jointly updated using
Eq.~\eqref{eqn:training-objective}. In the second step, the conditional score
model is additionally updated using the score-matching loss
$\mathcal{L}_{\mathrm{score}}$ without the weighting coefficient
$\lambda_{\mathrm{score}}$, with $\boldsymbol{z}_0$ detached from the
computational graph. This additional update mitigates the effect of the small
weighting coefficient $\lambda_{\mathrm{score}}$ on the training of the
conditional score model.

\subsection{Conditional Sampling}

At generation time, given a target property value $y$, a latent vector is
sampled from the conditional diffusion prior by numerically integrating the
generative SDE of Eq.~\eqref{eqn:reverse-sde} from $t = 1$ to
$t = t_{\epsilon}$ using the Euler--Maruyama method, starting from
$\boldsymbol{z}_1 \sim \mathcal{N}(\mathbf{0}, \boldsymbol{I})$. The resulting
latent vector $\boldsymbol{z}_{t_{\epsilon}}$ is treated as an approximate
sample from the conditional prior $p_{\psi}(\boldsymbol{z}_0 \mid y)$ and
passed to the decoder $p_{\theta}(\mathcal{G} \mid \boldsymbol{z}_0)$ to
generate a molecular graph.

To control the strength of property conditioning during generation, we employ
classifier-free guidance (CFG), \cite{HoSalimans2022} in which the guided noise
prediction is obtained as
\begin{equation}
  \tilde{\boldsymbol{\epsilon}}(\boldsymbol{z}_t, t, y)
  = \gamma \, \boldsymbol{\epsilon}_{\psi}(\boldsymbol{z}_t, t, y)
    + (1 - \gamma) \, \boldsymbol{\epsilon}_{u}(\boldsymbol{z}_t, t) ,
  \label{eqn:guidance}
\end{equation}
where $\gamma$ denotes the guidance scale, and $\boldsymbol{\epsilon}_{\psi}$
and $\boldsymbol{\epsilon}_{u}$ represent the conditional and unconditional
noise prediction networks, respectively. When $\gamma = 1$, the guided noise
prediction reduces to the conditional noise prediction, whereas $\gamma > 1$
strengthens the influence of the target property value.

The unconditional noise prediction network is trained separately after the
joint training of CDP-VAE, using latent vectors obtained from the trained
encoder with its parameters held fixed. Thus, CFG is applied only during
sampling and does not modify the training objective of CDP-VAE.

\subsection{Molecular Graph Representation and Model Architecture}

All models in this study encode and decode molecules using a molecular
hypergraph grammar (MHG). \cite{Kajino2019} An MHG is a context-free hypergraph
grammar inferred from a corpus of molecules. In a molecular hypergraph, atoms
correspond to hyperedges and bonds to hypernodes. Each molecule is represented
as a sequence of production rules that derives its molecular hypergraph. The
grammar ensures that molecular graphs generated through valid and complete
derivations satisfy chemical valence constraints.

The encoder and the decoder are Transformers operating on production rule
sequences. The encoder maps a production rule sequence to the parameters of
the approximate Gaussian posterior
$q_{\phi}(\boldsymbol{z}_0 \mid \mathcal{G})$. The decoder autoregressively
predicts production rules and is trained using teacher forcing, in
which the preceding ground-truth production rules are provided as input at each
decoding step. The reconstruction loss $\mathcal{L}_{\mathrm{recon}}$ is
computed as the sum of the token-wise cross-entropy losses. The noise
prediction network $\boldsymbol{\epsilon}_{\psi}$ adopts the
mixed prediction parameterization of LSGM, using a residual MLP conditioned on
the diffusion time and target property value. Details of the mixed prediction
parameterization and model architectures are provided in
Sections~\ref{app:sde} and~\ref{app:training} of the Supporting Information,
respectively.

\section{Experimental Setup}

\subsection{Dataset and Target Properties}

We use ZINC-250k, a subset of the ZINC database containing 250,000 drug-like
molecules. \cite{Sterling2015} A molecular hypergraph grammar was inferred from
the entire dataset, and production rules occurring five times or fewer were
discarded along with all molecules whose derivations contained any of these
rules. The
resulting dataset consists of 249,381 molecules, with a vocabulary of 489
production rules and a maximum sequence length of 32 tokens. The molecules were
randomly split into training, validation, and test sets containing 180,000,
20,000, and 49,381 molecules, respectively, using a fixed random seed.

We consider six molecular properties as generation targets and train a separate
conditional generative model for each property.
\begin{itemize}
  \item logP, the octanol--water partition coefficient, computed from the
    structure with RDKit. \cite{RDKit}
  \item QED, the quantitative estimate of drug-likeness, \cite{Bickerton2012}
    also computed with RDKit.
  \item logD, the lipophilicity at pH 7.4, from the MoleculeNet
    benchmark. \cite{Wu2018}
  \item log\,S, the aqueous solubility, from the ESOL
    dataset. \cite{Delaney2004}
  \item BACE1, the inhibitory activity against $\beta$-secretase 1, as
    pIC$_{50}$ values from ChEMBL. \cite{Gaulton2017}
  \item EGFR, the inhibitory activity against the epidermal growth factor
    receptor, as pIC$_{50}$ values from ChEMBL. \cite{Gaulton2017}
\end{itemize}

For logD, log\,S, BACE1, and EGFR, experimental property values are not
available for the molecules in ZINC-250k. We therefore train an ensemble of graph
neural networks as a surrogate property prediction model for each property
using the corresponding experimental dataset. The predicted property values
are used as property labels for the molecules in ZINC-250k. We adopt only
surrogate models that achieve a coefficient of determination of at least 0.4
on a held-out test set constructed using scaffold splitting. Details of the
model architectures, training procedures, and predictive performance are
provided in Section~\ref{app:surrogate} of the Supporting
Information.

For each target property requiring a surrogate model, the same surrogate model
is used to assign property values to the training molecules and to evaluate
the property values of molecules generated by all generative models. The
reported generation accuracy for these properties therefore reflects agreement
with the surrogate predictions rather than with experimental measurements.
Nevertheless, the use of the same surrogate model provides a consistent basis
for comparing conditional generation accuracy across models.
Each target property is standardized to zero
mean and unit variance using the statistics of the training set. The
conditional generative models are trained and conditioned on standardized
property values, whereas generation accuracy is evaluated on the original
property scale.

\subsection{Baseline and Ablation Models}

CDP-VAE is compared with two baseline models and two ablation models. All
models are implemented and trained in this study using the same molecular
representation, encoder and decoder architectures, latent dimensionality, and
data split, except for the modifications required by each model. This
controlled experimental setup allows us to investigate the effect of
incorporating target property information into latent representation learning
under comparable experimental conditions.

The two baseline models are the conditional VAE (CVAE) \cite{Kingma2014SSL,Sohn2015,Lim2018}
and the latent diffusion model (LDM). \cite{Rombach2022,Xu2023} The CVAE
takes the target property value as an additional input to both the encoder and
decoder while retaining an isotropic Gaussian prior. The LDM employs a
two-stage training procedure: a VAE with an isotropic Gaussian prior is first
trained, followed by the training of a conditional score model in the fixed
latent space.

The diffusion prior VAE (DP-VAE) follows the same two-stage training procedure
as the LDM but employs a different prior for latent representation learning.
In the first stage, the encoder, decoder, and unconditional diffusion prior
are jointly trained without using target property information. In the second
stage, a conditional score model is trained in the fixed latent space, as in
the LDM. Thus, LDM, DP-VAE, and CDP-VAE all perform conditional molecular
generation through conditional diffusion in the latent space but differ in the
priors used for latent representation learning: an isotropic Gaussian prior,
an unconditional diffusion prior, and a conditional diffusion prior,
respectively. The diffusion prior CVAE (DP-CVAE) extends the CVAE by replacing
its isotropic Gaussian prior with an unconditional diffusion prior while
retaining direct property conditioning of both the encoder and decoder.
Consequently, DP-CVAE does not require a second training stage for conditional
molecular generation.

The comparison among LDM, DP-VAE, and CDP-VAE allows us to investigate the
effect of the latent prior used during representation learning, while the
comparison with CVAE and DP-CVAE examines alternative mechanisms for
incorporating target property information.

\subsection{Training Details}

The latent dimensionality is set to $D = 90$ for all models. CDP-VAE is trained
from random initialization following the optimization procedure described in
the Methods section. Details of the model architectures, optimization settings,
diffusion parameters, and sampling and decoding procedures are provided in
Section~\ref{app:training} of the Supporting Information. The hardware and
software used in this study are described in Section~\ref{app:compute}.

To investigate the effect of the encoder variance on conditional molecular
generation, we consider both learnable and fixed encoder variances for DP-VAE,
DP-CVAE, and CDP-VAE. For the fixed-variance settings, we consider two values
corresponding to encoder entropies of 45 and 60 nats per molecule, which yield
$\log \sigma_q^2 = -1.84$ and $-1.50$, respectively. The value of 45 nats is
chosen based on the encoder entropy obtained after training DP-VAE with a
learnable encoder variance. These three variance settings are evaluated using
logP as the target property.

For each of these three models, the encoder variance setting is selected based
on its conditional generation performance for logP, and the selected setting is
subsequently used for all six target properties. The results of the comparison
among the encoder variance settings are provided in
Section~\ref{app:variance} of the Supporting Information.

\subsection{Evaluation Metrics}

We evaluate the models from two perspectives: conditional molecular generation
performance and the properties of the learned latent representations. For
conditional molecular generation, we assess generation accuracy
and the distributional similarity between generated and
test molecules. To characterize the learned latent representations, we conduct
probing analyses to investigate how target property information is encoded in
the latent space.

\subsubsection{Conditional Generation Metrics}

To evaluate conditional molecular generation, we select 50 target property
values at equally spaced quantile levels of the test-set property distribution
and generate 1,000 samples for each target value. By using equally spaced
quantile levels, the target property values are more densely spaced in regions
of higher property density in the test set. Consequently, the
distribution of the selected target property values approximates the empirical
property distribution of the test set, $p_{\mathrm{test}}(y)$. The same target
property values are used for all models.

Conditional generation accuracy is evaluated using the mean absolute error
(MAE) between the specified target property values and the property values of
the generated molecules. The property values of the generated molecules are
obtained using the same RDKit calculations or surrogate property prediction
models used to assign property values to the training molecules.

Distributional similarity between the generated molecules and the test set is
evaluated using the Fr\'{e}chet ChemNet Distance
(FCD) \cite{Preuer2018} and the KL score. \cite{Brown2019} Let
$p_{\mathrm{model}}(\mathcal{G} \mid y)$ denote the conditional distribution
of molecular graphs modeled by each generative model. By pooling the molecules
generated across all selected target property values
$y \sim p_{\mathrm{test}}(y)$, we obtain an approximate sample from the
marginal distribution
$p_{\mathrm{model}}(\mathcal{G}) = \mathbb{E}_{y \sim p_{\mathrm{test}}(y)}
\!\left[ p_{\mathrm{model}}(\mathcal{G} \mid y) \right]$. FCD and the KL score
are used to assess the similarity between this marginal distribution and the
empirical distribution of molecular graphs in the test set,
$p_{\mathrm{test}}(\mathcal{G})$. Lower FCD and higher KL scores indicate
greater distributional similarity.

We additionally evaluate the completion rate, uniqueness, and novelty of
generated molecules. Since the molecular hypergraph grammar ensures that
complete derivations satisfy chemical valence constraints, we report the
completion rate, defined as the fraction of sampled production rule sequences
that complete a derivation within the maximum decoding length. Uniqueness is
defined as the fraction of distinct molecules among the successfully generated
molecules, whereas novelty is defined as the fraction of successfully generated
molecules not present in the training set.

The MAE, uniqueness, and novelty are computed using all successfully generated
molecules, whereas the completion rate is computed using all 50,000 samples.
Since FCD and the KL score are sensitive to the sample size, both metrics are
computed using a randomly selected subset of 30,000 successfully generated
molecules for each model, with a fixed random seed.

\subsubsection{Latent Space Probing}

Probing is a technique for investigating what information is encoded in learned
representations and how it is encoded by training auxiliary prediction models
(probes) while keeping the representation model
fixed. \cite{Alain2017,Belinkov2022,Fender2025,Wang2023} In this study, we
employ Gaussian process (GP) regression \cite{Rasmussen2006} with a
squared-exponential kernel as a probe to investigate how target property
information is encoded in the learned molecular latent representations,
particularly how smoothly the target property varies across the latent space.

For the probing analyses, we use the mean of the encoder distribution
$q_{\phi}(\boldsymbol{z}_0 \mid \mathcal{G})$ as the molecular latent
representation, denoted by
$\boldsymbol{z} = \boldsymbol{\mu}_{\phi}(\mathcal{G}) \in \mathbb{R}^{D}$.
Given a dataset of $n$ molecules, let
$\boldsymbol{Z} = (\boldsymbol{z}^{(1)}, \dots, \boldsymbol{z}^{(n)})$ and
$\boldsymbol{y} = (y^{(1)}, \dots, y^{(n)})^{\top}$ denote their latent
representations and target property values, respectively. In GP regression, we
model the relationship between the latent representation $\boldsymbol{z}$ and
the target property $y$ using a latent function $f$ with a zero-mean GP prior
and additive Gaussian observation noise:
\begin{equation}
  p(\boldsymbol{f} \mid \boldsymbol{Z})
  = \mathcal{N}(\boldsymbol{f} \mid \mathbf{0}, \boldsymbol{K}) ,
  \qquad K_{ij} = k(\boldsymbol{z}^{(i)}, \boldsymbol{z}^{(j)}) ,
  \label{eqn:gp}
\end{equation}
\begin{equation}
  y^{(i)} = f(\boldsymbol{z}^{(i)}) + \varepsilon^{(i)} ,
  \qquad \varepsilon^{(i)} \sim \mathcal{N}(0, \sigma_{n}^{2}) ,
  \label{eqn:gp-likelihood}
\end{equation}
where $\boldsymbol{f} = (f(\boldsymbol{z}^{(1)}), \dots,
f(\boldsymbol{z}^{(n)}))^{\top}$, $k$ denotes the covariance function, and
$\sigma_{n}^{2}$ denotes the observation noise variance.

We employ a squared-exponential kernel with automatic relevance determination
(ARD) as the covariance function, \cite{Neal1996} which assigns a separate
length scale to each latent dimension,
\begin{equation}
  k(\boldsymbol{z}, \boldsymbol{z}')
  = \sigma_{f}^{2} \exp\!\left( -\frac{1}{2} \sum_{j=1}^{D}
      \frac{(z_{j} - z'_{j})^{2}}{\ell_{j}^{2}} \right) ,
  \label{eqn:ard-kernel}
\end{equation}
where $\sigma_{f}^{2}$ denotes the signal variance and $\ell_{j}$ denotes the
length scale associated with the $j$-th latent dimension. The hyperparameters
$\sigma_{f}$, $\sigma_{n}$, and $\{\ell_{j}\}_{j=1}^{D}$ are optimized by
maximizing the log marginal likelihood (lml), whose analytical expression is
provided in Section~\ref{app:probe-fit} of the Supporting Information. We use
the optimized lml to evaluate how well the relationship between the latent
representations and the target property can be modeled by GP regression.

Given the training data $(\boldsymbol{Z}, \boldsymbol{y})$, the posterior
predictive distribution of the target property at a latent vector
$\boldsymbol{z}$ is given by
\begin{equation}
  p(y^{*} \mid \boldsymbol{z}, \boldsymbol{Z}, \boldsymbol{y})
  = \mathcal{N}\!\left( y^{*} ; \mu(\boldsymbol{z}),
      s^{2}(\boldsymbol{z}) \right) ,
  \label{eqn:gp-posterior-predictive}
\end{equation}
where $\mu(\boldsymbol{z})$ and $s^{2}(\boldsymbol{z})$ denote the predictive
mean and variance, respectively. Their analytical expressions are provided in
Section~\ref{app:gp-predictive} of the Supporting
Information. \cite{Rasmussen2006} To evaluate predictive performance on
held-out molecules, we employ the mean log predictive density (lpd), which
accounts for both predictive accuracy and uncertainty.

To investigate how smoothly the target property varies in the learned latent
space, we analyze the fitted length scales of the ARD kernel in
Eq.~\eqref{eqn:ard-kernel}. The length scale $\ell_{j}$ determines how rapidly
the correlation between function values decreases with distance along the
$j$-th latent dimension. A larger length scale suggests that the target
property varies more gradually along the corresponding latent dimension. To
make the length scales comparable across latent dimensions and generative
models, we standardize each latent dimension before fitting the GP. We compare
the medians and distributions of the fitted length scales across generative
models.

To investigate how target property information is distributed across the latent
dimensions, we employ the KL-based relevance measure proposed by Paananen et
al. \cite{Paananen2019} This measure quantifies the sensitivity of the
posterior predictive distribution to a small perturbation along each latent
dimension, accounting for changes in both the predictive mean and variance. The
local relevance of the $j$-th latent dimension at a latent vector
$\boldsymbol{z}$ is defined as
\begin{equation}
  r_{j}(\boldsymbol{z})
  = \frac{1}{\Delta} \sqrt{2 \, D_{\mathrm{KL}}\!\left(
      p(y^{*} \mid \boldsymbol{z}, \boldsymbol{Z}, \boldsymbol{y})
      \,\middle\|\,
      p(y^{*} \mid \boldsymbol{z} + \Delta \boldsymbol{e}_{j},
        \boldsymbol{Z}, \boldsymbol{y}) \right)} ,
  \label{eqn:kl-sensitivity}
\end{equation}
where $\boldsymbol{e}_{j}$ denotes the $j$-th unit vector and $\Delta$ denotes
the perturbation magnitude. Since both posterior predictive distributions are
Gaussian, the KL divergence in Eq.~\eqref{eqn:kl-sensitivity} can be evaluated
analytically, as described in Section~\ref{app:gp-predictive} of the Supporting
Information. We set $\Delta = 10^{-4}$ in the standardized latent space and
obtain the relevance $w_{j}$ of each latent dimension by averaging
$r_{j}(\boldsymbol{z})$ over 1,000 molecules from the training data of the GP
probe. Finally, we use the participation ratio (PR) of the relevance scores
$\{w_{j}\}_{j=1}^{D}$ to estimate the effective number of latent dimensions
contributing to target property prediction. \cite{Hill1973}

The probing analyses are conducted for LDM, DP-VAE, and CDP-VAE, whose encoders
take only molecular graphs as input. This comparison allows us to investigate
how the prior used during latent representation learning affects the encoding
of target property information. CVAE and DP-CVAE are excluded from the probing
analyses because their encoders explicitly receive the target property values
as additional inputs.

For the probing analyses, we use the 49,381 molecules in the test set of the
generative models. These molecules are randomly divided into training,
validation, and test pools containing 25,000, 5,000, and 19,381 molecules,
respectively. To reduce the computational cost of exact GP regression, we
randomly sample 10,000 molecules from the training pool without replacement to
fit the GP and use all 5,000 molecules in the validation pool for GP model
selection. Predictive performance is evaluated on all 19,381 molecules in the
test pool. The same training, validation, and test sets are used across all
generative models and target properties. Each latent dimension is standardized
using the statistics of all 49,381 molecules, whereas the target property
values are standardized using the statistics of the training subset.

The GP hyperparameters are optimized by maximizing the lml on the training
data.
During optimization, we evaluate the lpd on the validation data at every step.
We report the lml obtained at the final optimization step, whereas the GP model
with the highest validation lpd is used to evaluate predictive performance and
analyze the length scales and KL-based relevance scores. Details of the optimization
procedure are provided in Section~\ref{app:probe-fit} of the Supporting
Information.

\section{Results}

\subsection{Conditional Generation Accuracy}

Table~\ref{tbl:mae} summarizes the conditional generation accuracy of the
compared models. Because the MAE is expressed in the units of each property,
MAEs are not directly comparable across target properties. To summarize the
generation accuracy of a model over all target properties, we therefore use
the normalized mean MAE
\begin{equation}
  \mathrm{nMean\,MAE}
  = \frac{1}{K} \sum_{j=1}^{K} \frac{\mathrm{MAE}_{j}}{\sigma_{j}} ,
  \label{eqn:nmean}
\end{equation}
where $K$ is the number of target properties, $\mathrm{MAE}_{j}$ is the MAE
for the $j$-th target property, and $\sigma_{j}$ is the standard deviation of
that property over the test set.
CDP-VAE with
$\gamma = 2$ achieves the lowest MAE across all six target properties and the
lowest nMean MAE of 0.532. Even without additional guidance
($\gamma = 1$), CDP-VAE achieves lower MAEs than LDM and DP-VAE evaluated at
the same guidance scale for all six properties.

\begin{table}[H]
  \caption{Generation accuracy, measured by the MAE between the
    specified target value and the property value of the generated molecules,
    in the units of each property. The last column reports the nMean MAE
    defined in Eq.~\eqref{eqn:nmean}. Lower is better; the best value in each
    column is in bold.}
  \label{tbl:mae}
  \centering
  \begin{tabular}{lcrrrrrrr}
    \hline
    \multirow{2}{*}{Model} & \multirow{2}{*}{$\gamma$}
      & \multicolumn{6}{c}{Molecular property}
      & \multirow{2}{*}{nMean} \\
    & & logP & QED & BACE1 & EGFR & logD & log\,S & \\
    \hline
    CVAE                         & ---
      & 0.608 & 0.089 & 1.162 & 0.568 & 0.991 & 0.575 & 0.702 \\
    DP-CVAE                      & ---
      & 1.441 & 0.139 & 1.466 & 0.657 & 1.705 & 0.946 & 1.064 \\
    LDM                          & 1
      & 0.875 & 0.092 & 1.102 & 0.557 & 1.068 & 0.607 & 0.737 \\
    LDM                          & 2
      & 0.779 & 0.084 & 0.972 & 0.503 & 0.913 & 0.539 & 0.655 \\
    DP-VAE                       & 1
      & 0.667 & 0.074 & 1.007 & 0.515 & 0.901 & 0.511 & 0.631 \\
    DP-VAE                       & 2
      & 0.604 & 0.066 & 0.871 & 0.458 & 0.768 & 0.443 & 0.555 \\
    \hline
    CDP-VAE                      & 1
      & 0.623 & 0.067 & 0.968 & 0.497 & 0.853 & 0.485 & 0.597 \\
    CDP-VAE                      & 2
      & \textbf{0.589} & \textbf{0.060} & \textbf{0.844} & \textbf{0.443}
      & \textbf{0.736} & \textbf{0.432} & \textbf{0.532} \\
    \hline
  \end{tabular}
\end{table}

Increasing the guidance scale from $\gamma = 1$ to $\gamma = 2$ improves
conditional generation accuracy for all three models employing CFG.
Specifically, the nMean MAE decreases from 0.737 to 0.655 for LDM,
from 0.631 to 0.555 for DP-VAE, and from 0.597 to 0.532 for CDP-VAE.
Among the three models employing conditional diffusion in the latent space
(LDM, DP-VAE, and CDP-VAE), the MAE consistently decreases from LDM to DP-VAE
and then to CDP-VAE for all six target properties at both guidance scales.
CVAE achieves an nMean MAE of 0.702, which is lower than those of LDM
at $\gamma = 1$ and DP-CVAE. DP-CVAE exhibits the highest MAE for all six
target properties.

\begin{figure}[H]
  \centering
  \includegraphics[width=\linewidth]{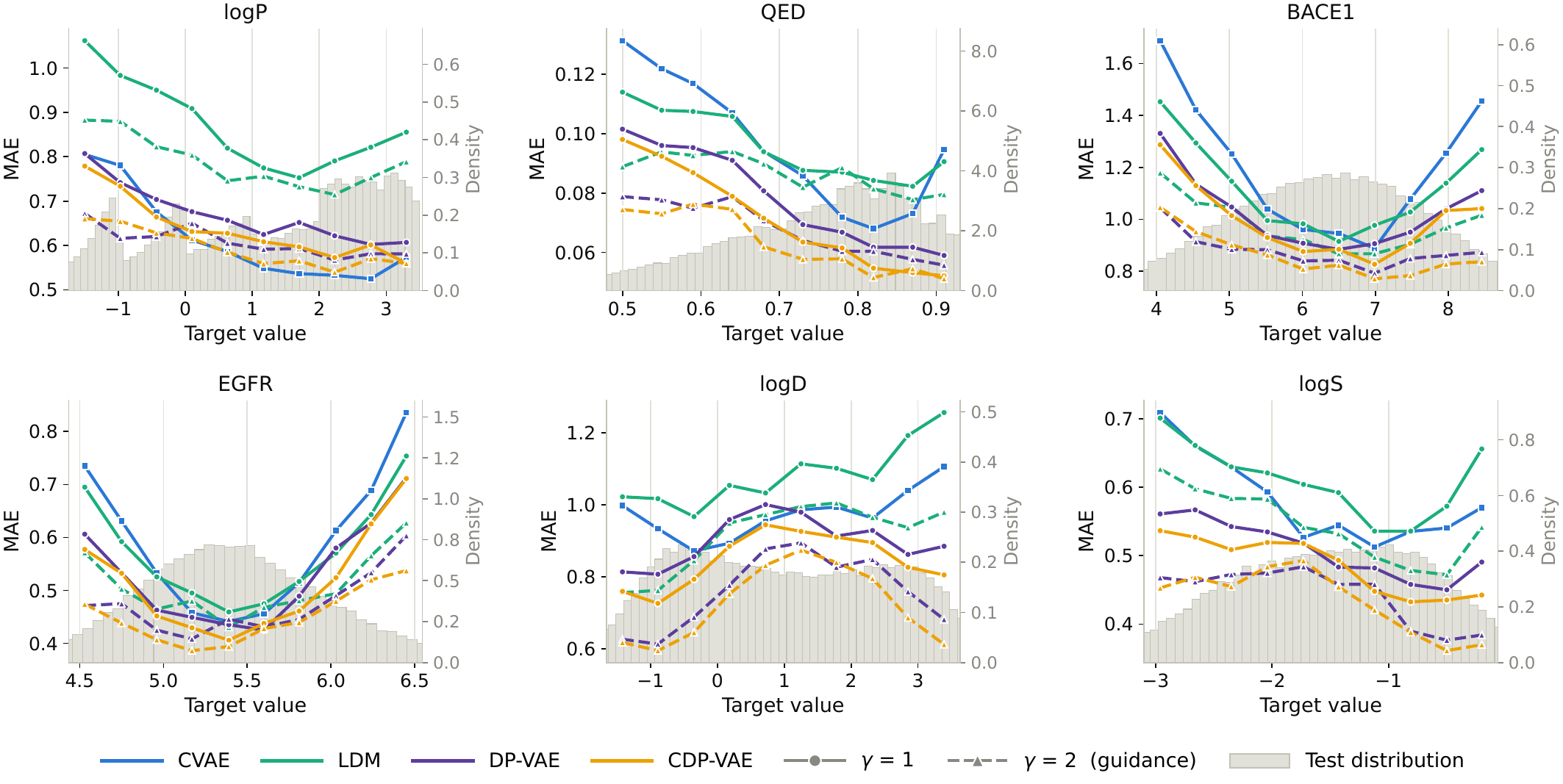}
  \caption{Mean absolute error as a function of the target property value. The
    gray histograms represent the property distributions of the test set
    (right vertical axis).}
  \label{fgr:mae-sweep}
\end{figure}

To further investigate how conditional generation accuracy varies across the
property range, we select 10 equally spaced target property values between the
5th and 95th percentiles of the test-set property distribution, rather than
selecting target values at equally spaced quantile levels. For each target
property value, we generate 1,000 samples and compute the MAE using all
successfully generated molecules. Figure~\ref{fgr:mae-sweep} shows the MAE as
a function of the target property value, together with the corresponding
property distributions of the test set.

For most models and target properties, the MAE tends to be lower in regions of
higher density in the test-set property distribution and higher in regions of
lower density. This tendency is particularly pronounced for CVAE when
generating molecules conditioned on BACE1 and EGFR, for which the MAEs near
the boundaries of the evaluated property ranges are substantially higher than
those near their centers.
For LDM, DP-VAE, and CDP-VAE, increasing the guidance scale from $\gamma = 1$
to $\gamma = 2$ reduces the MAE over most of the evaluated property ranges. For
example, at the upper end of the EGFR range, the MAE of CDP-VAE decreases from
approximately 0.71 to 0.54.
CDP-VAE with $\gamma = 2$ achieves the lowest MAE at most of the evaluated
target property values, although CVAE achieves lower MAEs in parts of the logP
range.

\subsection{Distributional Similarity}

Tables~\ref{tbl:fcd} and~\ref{tbl:kl} summarize the distributional similarity
between the generated molecules and the test set in terms of FCD and the KL
score, respectively. CDP-VAE with $\gamma = 1$ achieves the lowest FCD and the
highest KL score for all six target properties, with mean values of 0.378 and
0.950, respectively.

\begin{table}[H]
  \caption{Fr\'{e}chet ChemNet Distance between the generated molecules and the
    test set, by target property. Lower is better; the best value in each
    column is in bold.}
  \label{tbl:fcd}
  \centering
  \begin{tabular}{lcrrrrrrr}
    \hline
    \multirow{2}{*}{Model} & \multirow{2}{*}{$\gamma$}
      & \multicolumn{6}{c}{Molecular property}
      & \multirow{2}{*}{Mean} \\
    & & logP & QED & BACE1 & EGFR & logD & log\,S & \\
    \hline
    CVAE                         & ---
      & 0.647 & 0.673 & 0.689 & 0.727 & 0.680 & 0.668 & 0.681 \\
    DP-CVAE                      & ---
      & 0.563 & 0.516 & 0.485 & 0.494 & 0.503 & 0.520 & 0.514 \\
    LDM                          & 1
      & 0.792 & 0.801 & 0.780 & 0.794 & 0.794 & 0.782 & 0.790 \\
    LDM                          & 2
      & 0.830 & 0.862 & 0.854 & 0.877 & 0.809 & 0.842 & 0.846 \\
    DP-VAE                       & 1
      & 0.466 & 0.476 & 0.491 & 0.490 & 0.479 & 0.480 & 0.480 \\
    DP-VAE                       & 2
      & 0.499 & 0.517 & 0.506 & 0.524 & 0.495 & 0.497 & 0.506 \\
    \hline
    CDP-VAE                      & 1
      & \textbf{0.368} & \textbf{0.374} & \textbf{0.373} & \textbf{0.382}
      & \textbf{0.384} & \textbf{0.387} & \textbf{0.378} \\
    CDP-VAE                      & 2
      & 0.463 & 0.489 & 0.478 & 0.467 & 0.451 & 0.467 & 0.469 \\
    \hline
  \end{tabular}
\end{table}

\begin{table}[H]
  \caption{KL score of the generated molecules against the test set,
    by target property. Higher is better; the best value in each column is in
    bold.}
  \label{tbl:kl}
  \centering
  \begin{tabular}{lcrrrrrrr}
    \hline
    \multirow{2}{*}{Model} & \multirow{2}{*}{$\gamma$}
      & \multicolumn{6}{c}{Molecular property}
      & \multirow{2}{*}{Mean} \\
    & & logP & QED & BACE1 & EGFR & logD & log\,S & \\
    \hline
    CVAE                         & ---
      & 0.936 & 0.935 & 0.928 & 0.933 & 0.932 & 0.924 & 0.931 \\
    DP-CVAE                      & ---
      & 0.924 & 0.939 & 0.943 & 0.943 & 0.936 & 0.938 & 0.937 \\
    LDM                          & 1
      & 0.921 & 0.926 & 0.921 & 0.924 & 0.925 & 0.927 & 0.924 \\
    LDM                          & 2
      & 0.921 & 0.915 & 0.916 & 0.915 & 0.912 & 0.915 & 0.916 \\
    DP-VAE                       & 1
      & 0.951 & 0.945 & 0.939 & 0.942 & 0.945 & 0.945 & 0.945 \\
    DP-VAE                       & 2
      & 0.946 & 0.941 & 0.941 & 0.941 & 0.942 & 0.943 & 0.942 \\
    \hline
    CDP-VAE                      & 1
      & \textbf{0.954} & \textbf{0.948} & \textbf{0.947} & \textbf{0.946}
      & \textbf{0.954} & \textbf{0.949} & \textbf{0.950} \\
    CDP-VAE                      & 2
      & 0.945 & 0.944 & 0.936 & 0.934 & 0.943 & 0.939 & 0.940 \\
    \hline
  \end{tabular}
\end{table}

Increasing the guidance scale from $\gamma = 1$ to $\gamma = 2$ increases the
mean FCD and decreases the mean KL score for LDM, DP-VAE, and CDP-VAE. For
CDP-VAE, the mean FCD increases from 0.378 to 0.469, while the mean KL score
decreases from 0.950 to 0.940. Nevertheless, CDP-VAE with $\gamma = 2$ achieves
a lower mean FCD than all other models under the evaluated settings.
Among LDM, DP-VAE, and CDP-VAE, the FCD consistently decreases in that order
for all six target properties at both guidance scales. The KL score also
increases in the same order for all six properties at $\gamma = 1$. At
$\gamma = 2$, however, DP-VAE achieves a slightly higher mean KL score (0.942)
than CDP-VAE (0.940).
LDM exhibits the highest mean FCD and the lowest mean KL score at both guidance
scales among the compared models. DP-CVAE achieves a lower mean FCD (0.514) and
a higher mean KL score (0.937) than CVAE (0.681 and 0.931, respectively),
despite exhibiting higher MAEs for all six target properties.

For each model under a given guidance setting, the FCD and KL score exhibit
relatively small variations across the six target properties. For example, the
FCD of CDP-VAE with $\gamma = 1$ ranges from 0.368 to 0.387, while its KL score
ranges from 0.946 to 0.954.

All models exhibit high completion rates, uniqueness, and novelty, as reported
in Table~\ref{tbl:quality} of the Supporting Information. The values averaged
across the six target properties range from 0.9982 to 0.9999 for the completion
rate, from 0.9923 to 0.9985 for uniqueness, and from 0.9999 to 1.0000 for
novelty. These results indicate that all models achieve comparable
performance in terms of these basic generation metrics.

\subsection{Probing the Latent Representations}

To characterize the learned latent representations, we conduct probing
analyses for LDM, DP-VAE, and CDP-VAE across the six target properties.

Table~\ref{tbl:probe} summarizes the lml and lpd obtained using GP regression
on the learned latent representations. For all six target properties, the lml
consistently increases from LDM to DP-VAE and then to CDP-VAE.

\begin{table}[H]
  \caption{Log marginal likelihood (lml) and mean log predictive density (lpd)
    of GP regression on the learned latent representations. Higher values are
    better; the best value in each column of each block is in bold.}
  \label{tbl:probe}
  \centering
  \begin{tabular}{llrrrrrr}
    \hline
    Quantity & Model & logP & QED & BACE1 & EGFR & logD & log\,S \\
    \hline
    \multirow{3}{*}{lml}
      & LDM     & $-4651.3$ & $-7967.6$ & $-10686.5$ & $-12094.5$
                & $-8517.5$ & $-7783.2$ \\
      & DP-VAE  & $-3253.7$ & $-7297.6$ & $-9982.6$ & $-11547.0$
                & $-8024.5$ & $-7307.8$ \\
      & CDP-VAE & $\mathbf{-2026.7}$ & $\mathbf{-6533.5}$ & $\mathbf{-9761.6}$
                & $\mathbf{-11539.9}$ & $\mathbf{-7694.5}$
                & $\mathbf{-7107.9}$ \\
    \hline
    \multirow{3}{*}{lpd}
      & LDM     & $-0.8093$ & 1.3528 & $-1.3053$ & $-0.6506$ & $-1.2066$
                & $-0.5470$ \\
      & DP-VAE  & $-0.6224$ & 1.4211 & $-1.2276$ & $-0.5821$ & $-1.1540$
                & $-0.4735$ \\
      & CDP-VAE & $\mathbf{-0.5054}$ & \textbf{1.5010} & $\mathbf{-1.2152}$
                & $\mathbf{-0.5799}$ & $\mathbf{-1.1205}$
                & $\mathbf{-0.4583}$ \\
    \hline
  \end{tabular}
\end{table}

\begin{figure}[H]
  \centering
  \includegraphics[width=0.8\linewidth]{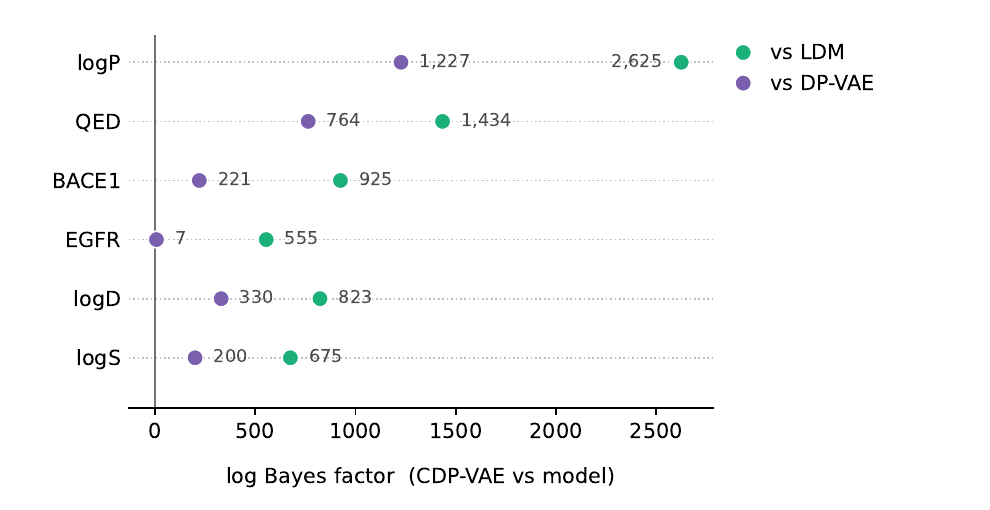}
  \caption{Log Bayes factors in favor of CDP-VAE, the difference between its
    lml and that of the model compared, for each of the six properties.
    Positive values favor CDP-VAE.}
  \label{fgr:probe-bf}
\end{figure}

Figure~\ref{fgr:probe-bf} shows the differences in lml between CDP-VAE and
each of the other two models for the six target properties. All differences
are positive, ranging from 7.1 for EGFR against DP-VAE to 2,624.6 for logP
against LDM. For all six target properties, the difference is larger between
CDP-VAE and LDM than between CDP-VAE and DP-VAE. These differences can be
interpreted as empirical Bayes estimates of the log Bayes factors in favor of
CDP-VAE. All twelve differences exceed the threshold for very strong evidence
according to the scale proposed by Kass and Raftery. \cite{Kass1995}

The lpd evaluated on the held-out molecules exhibits the same ordering as the
lml (Table~\ref{tbl:probe}). CDP-VAE achieves the highest lpd for all six
target properties, followed by DP-VAE and LDM.

Table~\ref{tbl:probe-kernel} summarizes the median length scales of the fitted
ARD kernel across the 90 latent dimensions for each target property. CDP-VAE
exhibits the largest median length scale for all target properties except QED,
for which LDM exhibits a slightly larger value (9.44 vs.\ 9.31). The mean of
the median length scales across the six target properties is 8.81, 8.77, and
9.58 for LDM, DP-VAE, and CDP-VAE, respectively.
Figure~\ref{fgr:probe-ls} of the Supporting Information shows the distributions
of the fitted length scales across the latent dimensions for each target
property.

\begin{table}[H]
  \caption{Median length scales of the fitted ARD kernel across the 90 latent
    dimensions for each target property. The last column is the mean over the
    six properties. The largest value in each column is in bold.}
  \label{tbl:probe-kernel}
  \centering
  \begin{tabular}{lrrrrrrr}
    \hline
    \multirow{2}{*}{Model}
      & \multicolumn{6}{c}{Molecular property}
      & \multirow{2}{*}{Mean} \\
    & logP & QED & BACE1 & EGFR & logD & log\,S & \\
    \hline
    LDM     & 10.18 & \textbf{9.44} & 8.68 & 6.90 & 8.71 & 8.97 & 8.81 \\
    DP-VAE  & 10.31 & 8.87 & 7.39 & 8.02 & 9.55 & 8.47 & 8.77 \\
    CDP-VAE & \textbf{10.82} & 9.31 & \textbf{9.00}
            & \textbf{8.79} & \textbf{9.79} & \textbf{9.79}
            & \textbf{9.58} \\
    \hline
  \end{tabular}
\end{table}

Table~\ref{tbl:probe-pr} summarizes the PRs calculated from the KL-based
relevance scores. Across all three generative models and six target properties,
the PR ranges from 65.2 to 76.6 out of the 90 latent dimensions. The mean PRs
across the six target properties are 69.2, 73.5, and 71.2 for LDM, DP-VAE, and
CDP-VAE, respectively. DP-VAE exhibits the highest PR for five of the six
target properties.

\begin{table}[H]
  \caption{Participation ratios (PRs) of the KL-based relevance scores across
    the 90 latent dimensions. The last column is the mean over the six
    properties.}
  \label{tbl:probe-pr}
  \centering
  \begin{tabular}{lrrrrrrr}
    \hline
    \multirow{2}{*}{Model}
      & \multicolumn{6}{c}{Molecular property}
      & \multirow{2}{*}{Mean} \\
    & logP & QED & BACE1 & EGFR & logD & log\,S & \\
    \hline
    LDM     & 68.0 & 67.7 & 72.6 & 69.2 & 72.0 & 65.5 & 69.2 \\
    DP-VAE  & 67.8 & 70.7 & 74.7 & 76.6 & 75.3 & 76.1 & 73.5 \\
    CDP-VAE & 65.2 & 70.3 & 74.3 & 69.5 & 71.8 & 75.9 & 71.2 \\
    \hline
  \end{tabular}
\end{table}

\subsection{Ablation Study: Effect of the Encoder Variance}

Table~\ref{tbl:variance} of the Supporting Information summarizes the
conditional generation performance of DP-VAE, DP-CVAE, and CDP-VAE for logP
under three encoder variance settings: a learnable variance and two fixed
variances corresponding to encoder entropies of 45 and 60 nats per molecule.
For CDP-VAE, both fixed-variance settings yield lower MAEs and FCDs and higher
KL scores than the learnable-variance setting at both guidance scales. In
contrast, fixing the encoder variance does not improve any of the three metrics
for DP-VAE and improves only the KL score for DP-CVAE. CDP-VAE exhibits
relatively small differences in generation performance between the two
fixed-variance settings.

Table~\ref{tbl:variance-cdp} summarizes the generation performance of CDP-VAE
under learnable and fixed encoder variance settings, averaged over the six
target properties. Fixing the encoder variance reduces the nMean MAE and the
mean FCD while increasing the mean KL score at both guidance scales.
Consistent improvements are observed for all six target properties, as shown
by the per-property results in Tables~\ref{tbl:mae}--\ref{tbl:kl} and
Table~\ref{tbl:variance-all} of the Supporting Information. These results
indicate that the benefits of fixing the encoder variance in CDP-VAE are not
specific to logP.

\begin{table}[H]
  \caption{Generation performance of CDP-VAE under learnable and fixed encoder
    variance settings, averaged over the six target properties. The fixed
    encoder variance corresponds to an encoder entropy ($\mathcal{H}$) of 60
    nats per molecule. The nMean MAE is defined in Eq.~\eqref{eqn:nmean}.
    Arrows indicate the direction of better performance.}
  \label{tbl:variance-cdp}
  \centering
  \begin{tabular}{lcrrr}
    \hline
    Encoder variance & $\gamma$ & nMean MAE ($\downarrow$)
      & Mean FCD ($\downarrow$) & Mean KL score ($\uparrow$) \\
    \hline
    Learnable               & 1 & 0.640 & 0.503 & 0.941 \\
    Learnable               & 2 & 0.582 & 0.646 & 0.928 \\
    \hline
    Fixed ($\mathcal{H} = 60$) & 1 & 0.597 & 0.378 & 0.950 \\
    Fixed ($\mathcal{H} = 60$) & 2 & 0.532 & 0.469 & 0.940 \\
    \hline
  \end{tabular}
\end{table}

To compare the models under the same encoder variance setting, we additionally
evaluate DP-VAE and DP-CVAE with a fixed encoder variance corresponding to an
encoder entropy of 60 nats per molecule, as used in CDP-VAE.
Table~\ref{tbl:variance-fixed} summarizes the generation performance averaged
over the six target properties, with per-property results provided in
Tables~\ref{tbl:h60-mae}--\ref{tbl:h60-kl} of the Supporting Information.
In contrast to CDP-VAE, fixing the encoder variance increases the nMean MAE
and the mean FCD for both DP-VAE and DP-CVAE and improves the mean KL score
only for DP-CVAE. Under the common fixed-variance setting, CDP-VAE outperforms
DP-VAE at the same guidance scale and DP-CVAE in all three aggregate
generation metrics
(Tables~\ref{tbl:variance-cdp} and \ref{tbl:variance-fixed}).

\begin{table}[H]
  \caption{Generation performance of DP-VAE and DP-CVAE under a fixed encoder
    variance corresponding to an encoder entropy of 60 nats per molecule,
    averaged over the six target properties. Values in parentheses denote the
    differences obtained by subtracting the corresponding values under the
    learnable-variance setting (Tables~\ref{tbl:mae}--\ref{tbl:kl}) from those
    under the fixed-variance setting. The nMean MAE is defined in
    Eq.~\eqref{eqn:nmean}. Arrows indicate the direction of better
    performance.}
  \label{tbl:variance-fixed}
  \centering
  \begin{tabular}{lcrrr}
    \hline
    Model & $\gamma$ & nMean MAE ($\downarrow$)
      & Mean FCD ($\downarrow$) & Mean KL score ($\uparrow$) \\
    \hline
    DP-CVAE & --- & 1.069 ($+0.005$) & 0.529 ($+0.015$) & 0.939 ($+0.002$) \\
    DP-VAE  & 1   & 0.636 ($+0.005$) & 0.505 ($+0.025$) & 0.944 ($-0.001$) \\
    DP-VAE  & 2   & 0.566 ($+0.011$) & 0.584 ($+0.078$) & 0.936 ($-0.006$) \\
    \hline
  \end{tabular}
\end{table}
\section{Discussion}

The conditional generation results demonstrate the advantage of CDP-VAE in
generating molecules with specified target property values. Among the three
models employing conditional diffusion in the latent space, namely LDM,
DP-VAE, and CDP-VAE, conditional generation accuracy consistently improves as
the latent prior used during representation learning changes from an isotropic
Gaussian prior to an unconditional diffusion prior and then to a conditional
diffusion prior. The improvement from LDM to DP-VAE suggests that employing a
more flexible latent prior during representation learning is beneficial for
conditional molecular generation. The further improvement from DP-VAE to
CDP-VAE suggests that explicitly incorporating target property information
into latent representation learning provides additional benefits beyond those
obtained by introducing a flexible latent prior.

In addition to improving conditional generation accuracy, CDP-VAE achieves
greater distributional similarity to the test set, particularly in terms of
FCD. This result suggests that incorporating target property information into
latent representation learning can improve conditional generation accuracy
without sacrificing the ability to reproduce the overall molecular
distribution. However, increasing the guidance scale improves conditional
generation accuracy at the expense of distributional similarity for all three
models employing classifier-free guidance. This trade-off suggests that
stronger guidance shifts the sampling distributions toward molecules that more
closely match the specified target property values, potentially reducing their
similarity to the underlying molecular
distribution. Nevertheless, even with stronger guidance, CDP-VAE maintains
a lower mean FCD than the other models under the evaluated settings.

The probing analyses provide further insights into the relationship between
conditional generation performance and the properties of the learned latent
representations. CDP-VAE consistently achieves higher lml and lpd than LDM and
DP-VAE across all six target properties. Given that the GP probe employs a
squared-exponential kernel, these results suggest that target property
information is encoded more smoothly in the latent representations learned by
CDP-VAE.

The analysis of the fitted length scales further supports this interpretation.
CDP-VAE exhibits larger median length scales than LDM and DP-VAE for most
target properties, suggesting that target property values vary more gradually
with changes in the latent representation. Such smooth variation may
facilitate the learning of conditional latent distributions by the diffusion
model, thereby contributing to improved conditional generation performance.
Meanwhile, the relatively high PRs obtained for all three models suggest that
target property information is distributed across a broad range of latent
dimensions rather than concentrated in a small subset. Taken together, these
results suggest that the improved conditional generation performance of
CDP-VAE is associated with smoother variation of target property values in the
latent space rather than with their concentration in fewer latent dimensions.

The ablation study reveals that fixing the encoder variance is particularly
beneficial for CDP-VAE, whereas the same constraint does not consistently
improve DP-VAE or DP-CVAE. During the joint training of CDP-VAE, changes in
both the mean and variance of the encoder distribution affect the latent
distributions that the conditional diffusion prior must learn. Fixing the
encoder variance eliminates the need to optimize the posterior variances,
which may facilitate the joint optimization of the encoder, decoder, and
conditional diffusion prior. Furthermore, CDP-VAE achieves better overall
generation performance than DP-VAE and DP-CVAE even when the encoder variance
is fixed to the same value across all three models
(Tables~\ref{tbl:variance-cdp} and \ref{tbl:variance-fixed}). This result
suggests that the improved
generation performance of CDP-VAE cannot be attributed solely to fixing the
encoder variance and that incorporating target property information into
latent representation learning provides additional benefits.

Taken together, these results suggest that the effectiveness of latent
representations for conditional molecular generation depends not only on their
ability to represent molecular structures but also on how target property
information is encoded within them. The probing analyses suggest that
explicitly incorporating target property information into latent
representation learning facilitates smoother variation of target property
values in the latent space. These findings highlight the importance of
considering target property information during latent representation learning
rather than introducing it only during conditional generation.

\section{Conclusions}

In this study, we investigated the effectiveness of property-aware molecular
representation learning for inverse molecular design. To this end, we proposed
CDP-VAE, which replaces the conventional Gaussian prior of a VAE with a
conditional diffusion prior and jointly optimizes the encoder, decoder, and
conditional prior. This formulation allows target property information to be
explicitly
incorporated into molecular latent representation learning through the
conditional latent prior.

Through comparisons with baseline and ablation models across six
physicochemical and bioactivity-related properties, we demonstrated that
CDP-VAE improves both conditional generation accuracy and distributional
similarity to the test set. Furthermore, probing analyses using GP regression
suggested that target property information is encoded more smoothly in the
latent representations learned by CDP-VAE than in those learned without
explicitly incorporating target property information. The ablation study also
showed that the improved generation performance of CDP-VAE cannot be
attributed solely to fixing the encoder variance. Taken together, these results
highlight the importance of explicitly incorporating target property
information into molecular latent representation learning for inverse
molecular design.

This study has two limitations. First, for four of the six target properties,
surrogate property prediction models are used to assign property values to the
training molecules and evaluate the generated molecules. Although the reported
conditional generation accuracy reflects agreement with surrogate predictions
rather than experimental measurements, the use of the same surrogate models
across all generative models provides a consistent basis for comparing their
conditional generation performance. Second, our experiments are limited to a
single molecular dataset and a molecular representation based on molecular
hypergraph grammar. Although the proposed framework is not specific to this
representation, further investigation using other molecular datasets and
representation schemes is needed to assess the generalizability of our
findings.

In future work, we aim to extend the proposed framework to multitask learning
using integrated molecular datasets covering multiple molecular properties.
Jointly incorporating information about multiple properties into latent
representation learning may lead to more generalizable molecular latent
representations, which are expected to improve conditional molecular
generation performance.

\section*{Supporting Information}

The Supporting Information is appended to this preprint and contains the
following material.
\begin{itemize}
  \item Equations of the latent diffusion process: the noise schedule, the
    coefficients of the perturbation kernel, the mixed prediction
    parameterization and the architecture of the score model
    (Section~\ref{app:sde}). Model architecture and training details: layer
    counts and widths, the optimizer settings, the parameters of the forward
    SDE and the sampling and decoding procedure
    (Section~\ref{app:training}). Surrogate property models: the architecture,
    the training procedure and the accuracy of each surrogate under a scaffold
    and a random split, and the size of each experimental dataset
    (Section~\ref{app:surrogate}). Computational environment: the hardware and
    the software used (Section~\ref{app:compute}). The posterior predictive
    distribution of the Gaussian process and the closed form of the divergence
    perturbing it (Section~\ref{app:gp-predictive}). The settings under which
    the Gaussian process probe is fitted, and the distributions of the fitted
    length scales for each target property
    (Section~\ref{app:probe-fit}). Encoder variance settings: the definition
    of the fixed values, every model under a learnable encoder variance and
    under two fixed ones for logP, CDP-VAE under a learnable variance for all
    six properties, and DP-VAE and DP-CVAE under the fixed encoder variance
    used for CDP-VAE (Section~\ref{app:variance}). Completion, uniqueness and
    novelty of the generated molecules for every model
    (Section~\ref{app:quality}).
\end{itemize}

\printbibliography


\clearpage
\setcounter{secnumdepth}{2}
\setcounter{section}{0}
\setcounter{figure}{0}
\setcounter{table}{0}
\setcounter{equation}{0}
\renewcommand{\thesection}{S\arabic{section}}
\renewcommand{\thesubsection}{S\arabic{section}.\arabic{subsection}}
\renewcommand{\thefigure}{S\arabic{figure}}
\renewcommand{\thetable}{S\arabic{table}}
\renewcommand{\theequation}{S\arabic{equation}}
\providecommand{\theHsection}{}
\providecommand{\theHsubsection}{}
\providecommand{\theHfigure}{}
\providecommand{\theHtable}{}
\providecommand{\theHequation}{}
\renewcommand{\theHsection}{SI.\arabic{section}}
\renewcommand{\theHsubsection}{SI.\arabic{section}.\arabic{subsection}}
\renewcommand{\theHfigure}{SI.\arabic{figure}}
\renewcommand{\theHtable}{SI.\arabic{table}}
\renewcommand{\theHequation}{SI.\arabic{equation}}

\begin{center}
  \large\bfseries Supporting Information
\end{center}

\section{Mathematical Formulation of the Latent Diffusion Model}
\label{app:sde}

This section describes the mathematical formulation of the diffusion processes
underlying the conditional prior in CDP-VAE.

\subsection{Forward Diffusion Process}
\label{app:sde-forward}

The noise schedule of the forward VP-SDE in Eq.~\eqref{eqn:forward-sde} is
defined as
\begin{equation}
  \beta(t) = \beta_{\min} + (\beta_{\max} - \beta_{\min}) \, t .
  \label{eqn:beta-schedule}
\end{equation}

The corresponding transition kernel is given by
\begin{equation}
  q(\boldsymbol{z}_t \mid \boldsymbol{z}_0)
  = \mathcal{N}\!\left(\boldsymbol{z}_t ;
      m_t \boldsymbol{z}_0, \, \sigma_t^2 \boldsymbol{I}\right) ,
  \label{eqn:kernel-gauss}
\end{equation}
where the mean coefficient $m_t$ and the variance $\sigma_t^2$ are given by
\begin{equation}
  m_t = \exp\!\left( -\frac{1}{2} \int_0^t \beta(s) \, \mathrm{d}s \right) ,
  \qquad
  \sigma_t^2
  = 1 - \exp\!\left( -\int_0^t \beta(s) \, \mathrm{d}s \right) .
  \label{eqn:kernel-full}
\end{equation}

This Gaussian transition kernel allows direct sampling of $\boldsymbol{z}_t$
from $\boldsymbol{z}_0$ at an arbitrary diffusion time $t$, as described in
Eq.~\eqref{eqn:kernel}.

\subsection{Generative SDE and Reverse-Time SDE}
\label{app:sde-reverse}

The conditional diffusion prior $p_{\psi}(\boldsymbol{z}_0 \mid y)$ is defined
as the marginal distribution at $t = 0$ of the generative SDE in
Eq.~\eqref{eqn:reverse-sde}, initialized with
$\boldsymbol{z}_1 \sim \mathcal{N}(\mathbf{0}, \boldsymbol{I})$. Applying the
forward diffusion process in Eq.~\eqref{eqn:forward-sde} to this conditional
prior yields the marginal distribution
\begin{equation}
  p_{\psi}^{\mathrm{fwd}}(\boldsymbol{z}_t \mid y)
  = \int q(\boldsymbol{z}_t \mid \boldsymbol{z}_0) \,
         p_{\psi}(\boldsymbol{z}_0 \mid y) \, \mathrm{d}\boldsymbol{z}_0 .
  \label{eqn:prior-marginal}
\end{equation}

The reverse-time SDE associated with this forward diffusion process is given
by \cite{Song2021}
\begin{equation}
  \mathrm{d}\boldsymbol{z}_t
  = \left[ -\frac{1}{2} \beta(t) \, \boldsymbol{z}_t
      - \beta(t) \, \nabla_{\boldsymbol{z}_t}
        \log p_{\psi}^{\mathrm{fwd}}(\boldsymbol{z}_t \mid y) \right]
      \mathrm{d}t
    + \sqrt{\beta(t)} \, \mathrm{d}\bar{\boldsymbol{w}} .
  \label{eqn:true-reverse-sde}
\end{equation}

Note that the learnable conditional score model
$\boldsymbol{s}_{\psi}(\boldsymbol{z}_t, t, y)$ in
Eq.~\eqref{eqn:reverse-sde} does not necessarily coincide with the score
function
$\nabla_{\boldsymbol{z}_t} \log p_{\psi}^{\mathrm{fwd}}(\boldsymbol{z}_t \mid
y)$ in Eq.~\eqref{eqn:true-reverse-sde}.

\subsection{Cross-Entropy Upper Bound and Denoising Score Matching}
\label{app:sde-bound}

Following LSGM \cite{Vahdat2021} and likelihood-weighted score
matching, \cite{SongMLE2021} the cross-entropy between the encoder
distribution and the conditional diffusion prior is upper-bounded by a
likelihood-weighted denoising score-matching objective with a
correction term. Assuming that the forward diffusion process reaches
the standard Gaussian distribution at $t = 1$, this upper bound is given by
\begin{equation}
  \begin{split}
    \mathbb{E}_{q_{\phi}}\!\left[
      -\log p_{\psi}(\boldsymbol{z}_0 \mid y) \right]
    &\leq \mathcal{U}_{\mathrm{CE}}(\mathcal{G}, y) \\
    &:= \mathbb{E}_{t} \Biggl[ \frac{\beta(t)}{2}
       \mathbb{E}_{q_{\phi}, \, q(\boldsymbol{z}_t \mid \boldsymbol{z}_0)}
       \!\left[ \left\lVert
         \nabla_{\boldsymbol{z}_t}
           \log q(\boldsymbol{z}_t \mid \boldsymbol{z}_0)
         - \boldsymbol{s}_{\psi}(\boldsymbol{z}_t, t, y)
       \right\rVert^{2} \right] \\
    &\qquad \underbrace{- \frac{D \beta(t)}{2}
       \left( \frac{1}{\sigma_{t}^{2}} - 1 \right)}
       _{\text{correction term}} \Biggr]
       + \frac{D}{2} \left( 1 + \log 2\pi \right) ,
  \end{split}
  \label{eqn:ce-bound}
\end{equation}
where $t \sim \mathcal{U}(0, 1)$, and the last term represents the
cross-entropy at $t = 1$. The correction term is independent of the trainable
parameters $\phi$ and $\psi$. For the Gaussian transition kernel in
Eq.~\eqref{eqn:kernel-gauss}, the conditional score function is given by
\begin{equation}
  \nabla_{\boldsymbol{z}_t} \log q(\boldsymbol{z}_t \mid \boldsymbol{z}_0)
  = -\frac{\boldsymbol{\epsilon}}{\sigma_{t}} .
  \label{eqn:kernel-score}
\end{equation}

Although the divergence arising from the denoising score-matching term is
analytically canceled by the correction term, we introduce a small
time cutoff $t_{\epsilon} > 0$ following LSGM \cite{Vahdat2021} to avoid
numerical instability near $t = 0$.
Integrating the correction term over the truncated time interval
$[t_{\epsilon}, 1]$ yields
\begin{equation}
  -\frac{D}{2} \int_{t_{\epsilon}}^{1} \beta(t)
    \left( \frac{1}{\sigma_{t}^{2}} - 1 \right) \mathrm{d}t
  = \frac{D}{2} \log \frac{\sigma_{t_{\epsilon}}^{2}}{\sigma_{1}^{2}} .
  \label{eqn:correction-integral}
\end{equation}

By combining this result with the terminal cross-entropy, substituting
Eqs.~\eqref{eqn:score-param} and~\eqref{eqn:kernel-score}, and using
$\sigma_{1}^{2} \approx 1$ and $1 - t_{\epsilon} \approx 1$, we obtain the
approximation to the cross-entropy upper bound given in
Eq.~\eqref{eqn:score}.

\subsection{Mixed Prediction Parameterization}
\label{app:sde-mixed}

Following LSGM, \cite{Vahdat2021} we parameterize the score model as a mixture
of the score function of a standard Gaussian distribution and a learnable
conditional score model. Using the relationship in
Eq.~\eqref{eqn:score-param}, the corresponding noise prediction network is
expressed as
\begin{equation}
  \boldsymbol{\epsilon}_{\psi}(\boldsymbol{z}_t, t, y)
  = \left( \mathbf{1} - \boldsymbol{\alpha}_{\psi}(t) \right) \odot
    \sigma_t \boldsymbol{z}_t
  + \boldsymbol{\alpha}_{\psi}(t) \odot
    \hat{\boldsymbol{\epsilon}}_{\psi}(\boldsymbol{z}_t, t, y) ,
  \label{eqn:mixed-prediction}
\end{equation}
where $\hat{\boldsymbol{\epsilon}}_{\psi}$ is a learnable conditional noise
prediction network, $\odot$ denotes the elementwise product, and the mixing
coefficients $\boldsymbol{\alpha}_{\psi}(t) \in (0,1)^{D}$ are parameterized
as
\begin{equation}
  \boldsymbol{\alpha}_{\psi}(t)
  = \mathrm{sigmoid}\!\left( \boldsymbol{\ell}_{\psi}(t) \right) .
  \label{eqn:mixing-coefficients}
\end{equation}

\begin{figure}[H]
  \centering
  \includegraphics{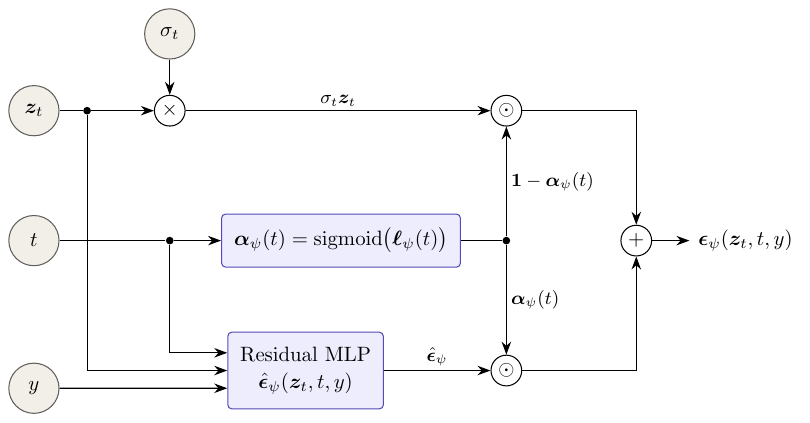}
  \caption{Schematic illustration of the mixed prediction parameterization in
    Eq.~\eqref{eqn:mixed-prediction}. The analytical Gaussian component and
    the learnable conditional noise prediction component are combined using
    time-dependent mixing coefficients.}
  \label{fgr:score-net}
\end{figure}

By incorporating the analytical score function of the standard Gaussian
distribution, this parameterization allows the learnable component to focus on
deviations from the Gaussian score. The time-dependent mixing coefficients
control the relative contributions of the two components at each diffusion
time. Figure~\ref{fgr:score-net} illustrates this parameterization.

\section{Model Architecture and Training Details}
\label{app:training}

The encoder and decoder are based on the Transformer architecture, each
consisting of three layers with eight attention heads and a hidden
dimensionality of 256. The input and output embeddings are shared, and the
latent dimensionality is set to $D = 90$. The encoder aggregates the hidden
states of the production rule sequence by sum pooling and maps the resulting
vector to the parameters of the Gaussian posterior distribution. When the
encoder variance is fixed, the encoder predicts only the posterior mean. The
decoder autoregressively predicts production rules using causal
self-attention.

The conditional noise prediction network
$\hat{\boldsymbol{\epsilon}}_{\psi}$ in Eq.~\eqref{eqn:mixed-prediction}
consists of four residual blocks with a hidden dimensionality of 512, layer
normalization, and leaky ReLU activation functions. The diffusion time is
embedded using a fixed sinusoidal encoding, whereas the target property value
is embedded using a two-layer multilayer perceptron (MLP). The resulting
embeddings are concatenated and supplied to each residual block. The
time-dependent mixing coefficients $\boldsymbol{\alpha}_{\psi}(t)$ in
Eq.~\eqref{eqn:mixing-coefficients} are obtained using a separate two-layer
MLP that takes the diffusion time embedding as input. This MLP is initialized
such that all mixing coefficients are 0.5 at the beginning of training.
For the VP-SDE, the noise schedule parameters are set to
$\beta_{\min} = 0.1$ and $\beta_{\max} = 20$, and the diffusion time cutoff is
set to $t_{\epsilon} = 10^{-2}$.

The encoder, decoder, and conditional score model are jointly trained from
random initialization for 2,000 epochs with a batch size of 200 using the Adam
optimizer. \cite{Kingma2015} For both the VAE and the score model, the
learning rate is linearly increased to $10^{-3}$ during the first 50 epochs
and subsequently decreased to $10^{-6}$ using cosine annealing. Gradient norm
clipping is applied with a maximum norm of 5. The weighting coefficients in
the training objective of Eq.~\eqref{eqn:training-objective} are set to
$\lambda_{\mathrm{score}} = 5 \times 10^{-4}$ and
$\lambda_{\mathrm{ent}} = 10^{-4}$. An exponential moving average (EMA) of the
score model parameters is maintained during training with a decay rate of
0.9999, and the EMA parameters are used during sampling.

During conditional generation, the generative SDE in
Eq.~\eqref{eqn:reverse-sde} is numerically integrated from $t = 1$ to
$t = t_{\epsilon}$ using the Euler--Maruyama method with $10^{4}$ uniformly
spaced time steps. The resulting latent vectors are decoded into sequences of
production rules through deterministic autoregressive decoding. Molecules with
more than 16 undetermined stereocenters are discarded. For the remaining
molecules, the stereoisomer whose molecular hypergraph best matches the
decoded hypergraph is selected.

\section{Surrogate Property Models}
\label{app:surrogate}

For four target properties (logD, log\,S, BACE1, and EGFR), experimental
property values are not available for the molecules in ZINC-250k. We therefore
train surrogate property prediction models using the corresponding
experimental datasets. Before training, the SMILES strings in each
experimental dataset are standardized, and the property values of entries with
identical standardized SMILES are averaged. The resulting unique molecules are
converted into molecular graphs for training the surrogate models.
Table~\ref{tbl:surrogate} summarizes the sizes of the datasets after
preprocessing.

Each surrogate property prediction model consists of an ensemble of six graph
neural networks (GNNs). Depending on the target property, we employ either a
graph isomorphism network (GIN) \cite{Xu2019} or its edge-aware variant
(GINE), \cite{Hu2020} as listed in Table~\ref{tbl:surrogate}. Each network
consists of three message-passing layers with a hidden dimensionality of 128,
residual connections, batch normalization, and a dropout rate of 0.1.
Molecular representations are obtained by mean pooling over the atom
representations, followed by a linear readout layer for property prediction.
The target property values are standardized using the statistics of the
training set, and the predicted values are subsequently transformed back to
their original scale.

Each network is trained by minimizing the mean squared error using the Adam
optimizer \cite{Kingma2015} for up to 500 epochs, with a batch size of 64, a
learning rate of $10^{-3}$, and a weight decay of $10^{-5}$. We employ a
reduce-on-plateau learning rate scheduler, gradient norm clipping with a
maximum norm of 5, and an exponential moving average of the model parameters
with a decay rate of 0.99. Early
stopping is performed based on the validation root mean squared error (RMSE),
with a patience of 40 epochs. The ensemble prediction is obtained by averaging
the predictions of the six networks.

To evaluate the generalization performance of the surrogate property
prediction models to unseen molecular scaffolds, we employ a scaffold split
based on Bemis--Murcko scaffolds. \cite{Wu2018} For each target property,
10\,\% of the molecules are held out as a common test set for all ensemble
members. The remaining molecules are independently divided into training and
validation sets for each ensemble member. A surrogate model is used for
assigning property values to ZINC-250k only if its ensemble prediction
achieves a coefficient of determination ($R^2$) of at least 0.4 on the
held-out test set. Table~\ref{tbl:surrogate} summarizes the dataset sizes and
predictive performance of the surrogate models.

For comparison, we also evaluate the predictive performance of the surrogate
models using a random split while keeping the model architectures, training
settings, and dataset sizes unchanged. As shown in
Table~\ref{tbl:surrogate-random}, the random split yields lower MAEs and
higher $R^2$ values than the scaffold split for all four target properties.
Since the surrogate
models are used to assign property values to molecules outside their training
datasets, we adopt the scaffold-split results as a more conservative
assessment of their predictive performance.

\begin{table}[H]
  \caption{Dataset sizes after preprocessing and predictive performance of the
    surrogate property prediction models for the four target properties.
    Predictive performance is evaluated on the common scaffold-split test set
    using the ensemble predictions.}
  \label{tbl:surrogate}
  \centering
  \begin{tabular}{llrrrrrr}
    \hline
    Property & Model & Molecules & Train $+$ val & Test
      & MAE & RMSE & $R^2$ \\
    \hline
    Lipophilicity (logD) & GINE & 4200 & 3780 & 420
      & 0.541 & 0.739 & 0.627 \\
    Solubility (log\,S)  & GIN  & 7322 & 6590 & 732
      & 0.822 & 1.132 & 0.435 \\
    BACE1 (pIC$_{50}$)   & GINE & 1513 & 1362 & 151
      & 0.661 & 0.849 & 0.456 \\
    EGFR (pIC$_{50}$)    & GINE & 6103 & 5493 & 610
      & 0.656 & 0.870 & 0.521 \\
    \hline
  \end{tabular}
\end{table}

\begin{table}[H]
  \caption{Predictive performance of the surrogate property prediction models
    under a random split. The model architectures, training settings, and
    dataset sizes are the same as those in Table~\ref{tbl:surrogate}.}
  \label{tbl:surrogate-random}
  \centering
  \begin{tabular}{llrrrrrr}
    \hline
    Property & Model & Molecules & Train $+$ val & Test
      & MAE & RMSE & $R^2$ \\
    \hline
    Lipophilicity (logD) & GINE & 4200 & 3780 & 420
      & 0.378 & 0.538 & 0.802 \\
    Solubility (log\,S)  & GIN  & 7322 & 6590 & 732
      & 0.445 & 0.666 & 0.882 \\
    BACE1 (pIC$_{50}$)   & GINE & 1513 & 1362 & 151
      & 0.572 & 0.789 & 0.690 \\
    EGFR (pIC$_{50}$)    & GINE & 6103 & 5493 & 610
      & 0.507 & 0.662 & 0.742 \\
    \hline
  \end{tabular}
\end{table}

After confirming that the surrogate models satisfy the aforementioned
performance criterion, we retrain each ensemble using the entire experimental
dataset, including the previously held-out test set. For each ensemble member,
the dataset is independently divided into training and validation sets, with
the validation set used for early stopping. The retrained surrogate models are
then used to assign property values to the molecules in ZINC-250k. Note that
the predictive performance reported in Tables~\ref{tbl:surrogate}
and~\ref{tbl:surrogate-random} is obtained before retraining.

Since the surrogate property prediction models are used to assign property
values to molecules outside their training datasets, the assigned property
values may be subject to prediction errors. However, for each target property,
the same surrogate model is used both to assign property values to the
molecules in ZINC-250k and to evaluate molecules generated by all generative
models. This provides a consistent basis for comparing conditional generation
performance across models. The reported generation accuracy should therefore
be interpreted as agreement with the surrogate predictions rather than with
experimental measurements.

\section{Computational Environment}
\label{app:compute}

All experiments are conducted on a workstation equipped with an NVIDIA GeForce
RTX 5090 GPU with 32\,GB of memory and an Intel Core Ultra 9 285K CPU. The
models are implemented using PyTorch 2.11.0 with CUDA
12.8 \cite{Paszke2019} and PyTorch Geometric 2.7.0. \cite{Fey2019} Molecular
preprocessing and property calculations are performed using RDKit
2026.03.2. \cite{RDKit}

\section{Posterior Predictive Distribution of the Gaussian Process}
\label{app:gp-predictive}

Given the training data $(\boldsymbol{Z}, \boldsymbol{y})$, the posterior
predictive distribution of the target property at a latent vector
$\boldsymbol{z}$ is given by \cite{Rasmussen2006}
\begin{equation}
  p(y^{*} \mid \boldsymbol{z}, \boldsymbol{Z}, \boldsymbol{y})
  = \mathcal{N}\!\left( y^{*} ; \mu(\boldsymbol{z}),
      s^{2}(\boldsymbol{z}) \right) ,
  \label{eqn:gp-predictive}
\end{equation}
where the predictive mean and variance are given by
\begin{equation}
  \begin{split}
    \mu(\boldsymbol{z}) &= \boldsymbol{k}(\boldsymbol{z})^{\top}
      \boldsymbol{K}_{y}^{-1} \boldsymbol{y} , \\
    s^{2}(\boldsymbol{z}) &= k(\boldsymbol{z}, \boldsymbol{z})
      - \boldsymbol{k}(\boldsymbol{z})^{\top} \boldsymbol{K}_{y}^{-1}
        \boldsymbol{k}(\boldsymbol{z}) + \sigma_{n}^{2} .
  \end{split}
  \label{eqn:gp-predictive-moments}
\end{equation}
Here, $\boldsymbol{k}(\boldsymbol{z}) \in \mathbb{R}^{n}$ is the vector whose
$i$-th element is $k(\boldsymbol{z}^{(i)}, \boldsymbol{z})$, and
$\boldsymbol{K}_{y} = \boldsymbol{K} + \sigma_{n}^{2} \boldsymbol{I}$ is the
covariance matrix of the observed property values. Once the GP hyperparameters
are fixed, the posterior predictive distribution can be evaluated at any
latent vector. This distribution is used to compute both the log predictive
density and the KL-based relevance measure described in the main text.

Since the posterior predictive distributions in
Eq.~\eqref{eqn:kl-sensitivity} are both Gaussian, their KL divergence can be
evaluated analytically. Let $\mu = \mu(\boldsymbol{z})$ and
$s^{2} = s^{2}(\boldsymbol{z})$ denote the predictive mean and variance at the
original latent vector, and let
$\mu' = \mu(\boldsymbol{z} + \Delta \boldsymbol{e}_{j})$ and
$s'^{2} = s^{2}(\boldsymbol{z} + \Delta \boldsymbol{e}_{j})$ denote those at
the perturbed latent vector. The KL divergence is then given by
\begin{equation}
  D_{\mathrm{KL}}\!\left(
    p(y^{*} \mid \boldsymbol{z}, \boldsymbol{Z}, \boldsymbol{y})
    \,\middle\|\,
    p(y^{*} \mid \boldsymbol{z} + \Delta \boldsymbol{e}_{j},
      \boldsymbol{Z}, \boldsymbol{y})
    \right)
  = \log \frac{s'}{s}
    + \frac{s^{2} + (\mu - \mu')^{2}}{2 s'^{2}} - \frac{1}{2} .
  \label{eqn:gaussian-kl}
\end{equation}
As shown in Eq.~\eqref{eqn:gaussian-kl}, the KL-based relevance measure
accounts for changes in both the predictive mean and variance induced by the
perturbation.

\section{Fitting the Gaussian Process Probe}
\label{app:probe-fit}

The log marginal likelihood (lml) of the observed property values is given
by \cite{Rasmussen2006}
\begin{equation}
  \log p(\boldsymbol{y} \mid \boldsymbol{Z})
  = -\frac{1}{2} \boldsymbol{y}^{\top} \boldsymbol{K}_{y}^{-1} \boldsymbol{y}
    - \frac{1}{2} \log \lvert \boldsymbol{K}_{y} \rvert
    - \frac{n}{2} \log 2\pi ,
  \qquad \boldsymbol{K}_{y} = \boldsymbol{K} + \sigma_{n}^{2} \boldsymbol{I} .
  \label{eqn:gp-evidence}
\end{equation}

The GP hyperparameters are optimized by maximizing the lml in
Eq.~\eqref{eqn:gp-evidence} using the Adam optimizer \cite{Kingma2015} for 300
optimization steps with a learning rate of $0.1$. The length scales of all
latent dimensions are initialized to $\sqrt{D}$, taking into account that the
expected squared Euclidean distance between two independently sampled
standardized latent vectors is $2D$. The mean log predictive density (lpd) on
the validation set is evaluated at every optimization step. The GP model
achieving the highest validation lpd is used to evaluate predictive
performance and analyze the length scales and KL-based relevance scores,
whereas the lml is reported at the final optimization step.

\begin{figure}[H]
  \centering
  \includegraphics[width=\linewidth]{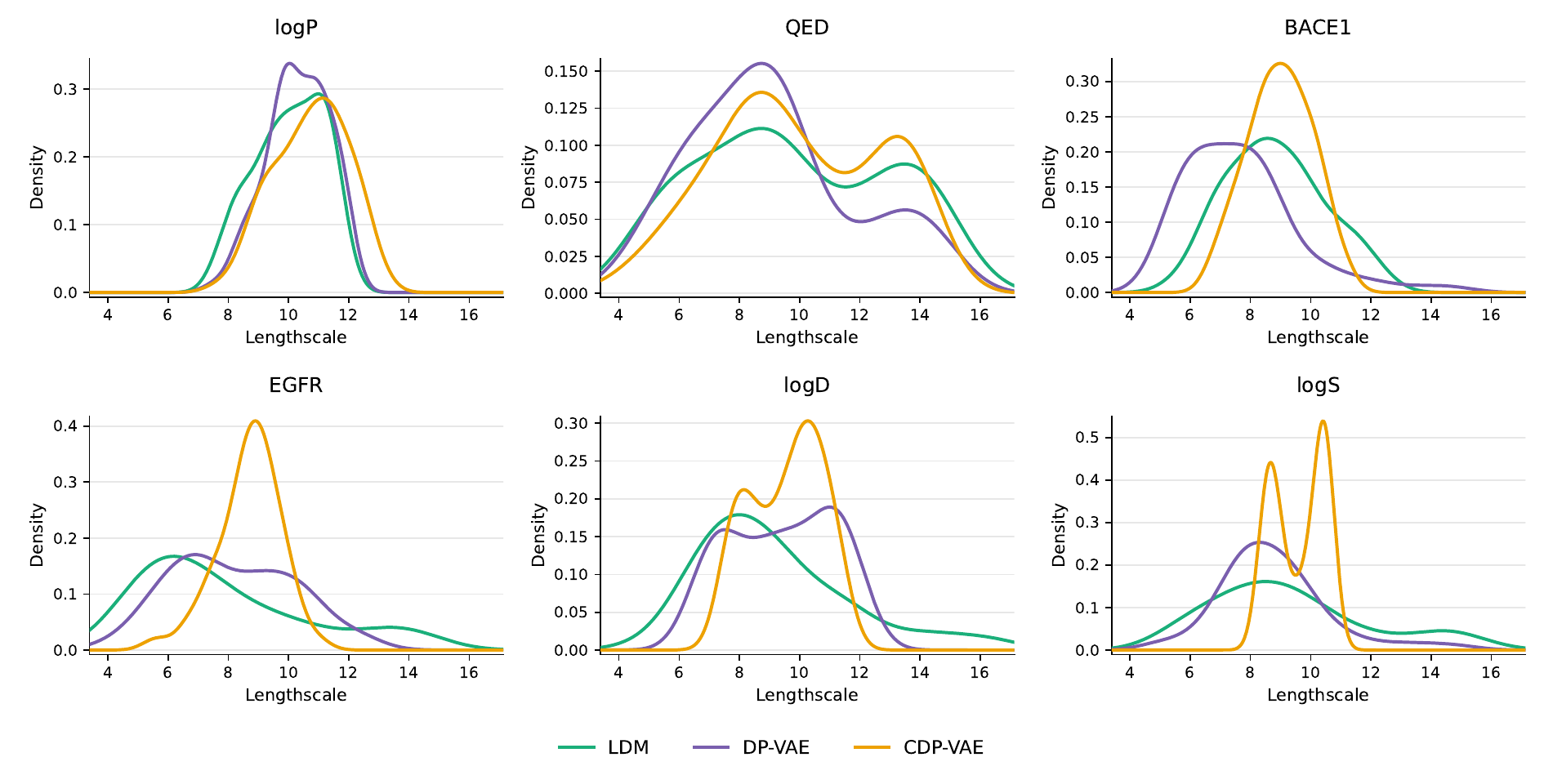}
  \caption{Kernel density estimates of the fitted length scales of the ARD
    kernel across the 90 latent dimensions, shown separately for each of the
    six target properties.}
  \label{fgr:probe-ls}
\end{figure}

Figure~\ref{fgr:probe-ls} shows the distributions of the fitted length scales
across the 90 latent dimensions for each target property and generative model.
The median length scales are reported in Table~\ref{tbl:probe-kernel} of the
main text.

\section{Encoder Variance Settings}
\label{app:variance}

We consider both learnable and fixed encoder variances. For the fixed-variance
settings, the encoder covariance is set to
$\sigma_q^2 \boldsymbol{I}$ for all molecules. Given a reference encoder
entropy $\mathcal{H}_{\mathrm{ref}}$, the corresponding log-variance is
obtained as
\begin{equation}
  \log \sigma_q^2
  = \frac{2 \mathcal{H}_{\mathrm{ref}}}{D} - 1 - \log (2\pi) .
  \label{eqn:fixed-variance}
\end{equation}
We consider two reference entropy values,
$\mathcal{H}_{\mathrm{ref}} = 45$ and $60$ nats per molecule, corresponding to
$\log \sigma_q^2 = -1.84$ and $-1.50$, respectively. The reference value of 45
nats is chosen based on the encoder entropy obtained after training DP-VAE
with a learnable encoder variance (45.9 nats per molecule).

Table~\ref{tbl:variance} summarizes the conditional generation performance of
DP-VAE, DP-CVAE, and CDP-VAE under the three encoder variance settings using
logP as the target property. For each model, the encoder variance setting is
selected based on its conditional generation performance for logP and
subsequently used for all six target properties.

\begin{table}[H]
  \caption{Conditional generation performance for logP under three encoder
    variance settings: a learnable variance and fixed variances corresponding
    to encoder entropies ($\mathcal{H}$) of 45 and 60 nats per molecule.
    Arrows indicate the direction of better performance.}
  \label{tbl:variance}
  \centering
  \begin{tabular}{llcrrr}
    \hline
    Model & Variance & $\gamma$ & MAE ($\downarrow$) & FCD ($\downarrow$)
      & KL score ($\uparrow$) \\
    \hline
    \multirow{6}{*}{DP-VAE}
      & learnable            & 1 & 0.6673 & 0.4661 & 0.9512 \\
      & learnable            & 2 & 0.6043 & 0.4989 & 0.9458 \\
      & $\mathcal{H} = 45$   & 1 & 0.6730 & 0.4970 & 0.9492 \\
      & $\mathcal{H} = 45$   & 2 & 0.6163 & 0.5632 & 0.9394 \\
      & $\mathcal{H} = 60$   & 1 & 0.6712 & 0.4752 & 0.9473 \\
      & $\mathcal{H} = 60$   & 2 & 0.6129 & 0.5612 & 0.9436 \\
    \hline
    \multirow{3}{*}{DP-CVAE}
      & learnable            & --- & 1.4412 & 0.5635 & 0.9244 \\
      & $\mathcal{H} = 45$   & --- & 1.4620 & 0.5764 & 0.9316 \\
      & $\mathcal{H} = 60$   & --- & 1.4551 & 0.5996 & 0.9344 \\
    \hline
    \multirow{6}{*}{CDP-VAE}
      & learnable            & 1 & 0.6853 & 0.5191 & 0.9419 \\
      & learnable            & 2 & 0.6569 & 0.6906 & 0.9251 \\
      & $\mathcal{H} = 45$   & 1 & 0.6249 & 0.3732 & 0.9527 \\
      & $\mathcal{H} = 45$   & 2 & 0.5919 & 0.4726 & 0.9440 \\
      & $\mathcal{H} = 60$   & 1 & 0.6225 & 0.3679 & 0.9537 \\
      & $\mathcal{H} = 60$   & 2 & 0.5888 & 0.4631 & 0.9447 \\
    \hline
  \end{tabular}
\end{table}

Table~\ref{tbl:variance-all} summarizes the conditional generation performance
of CDP-VAE with a learnable encoder variance across all six target properties.
Compared with the fixed-variance setting reported in
Tables~\ref{tbl:mae}--\ref{tbl:kl} of the main text, the learnable-variance
setting yields higher MAEs and FCDs and lower KL scores for all six target
properties at both guidance scales. These results indicate that the benefits
of fixing the encoder variance in CDP-VAE are not specific to logP.

\begin{table}[H]
  \caption{Conditional generation performance of CDP-VAE with a learnable
    encoder variance across six target properties. The corresponding results
    for the fixed-variance setting are reported in
    Tables~\ref{tbl:mae}--\ref{tbl:kl} of the main text. The last column shows
    the nMean MAE defined in Eq.~\eqref{eqn:nmean} of the main text for the
    MAE and the mean across the six target properties for the FCD and the KL
    score. Arrows indicate the direction of better
    performance.}
  \label{tbl:variance-all}
  \centering
  \begin{tabular}{lcrrrrrrr}
    \hline
    \multirow{2}{*}{Quantity} & \multirow{2}{*}{$\gamma$}
      & \multicolumn{6}{c}{Molecular property}
      & \multirow{2}{*}{Mean / nMean} \\
    & & logP & QED & BACE1 & EGFR & logD & log\,S & \\
    \hline
    \multirow{2}{*}{MAE ($\downarrow$)}
      & 1 & 0.685 & 0.076 & 1.014 & 0.513 & 0.922 & 0.519 & 0.640 \\
      & 2 & 0.657 & 0.072 & 0.891 & 0.467 & 0.810 & 0.468 & 0.582 \\
    \hline
    \multirow{2}{*}{FCD ($\downarrow$)}
      & 1 & 0.519 & 0.520 & 0.482 & 0.508 & 0.494 & 0.493 & 0.503 \\
      & 2 & 0.691 & 0.695 & 0.617 & 0.646 & 0.611 & 0.619 & 0.646 \\
    \hline
    \multirow{2}{*}{KL score ($\uparrow$)}
      & 1 & 0.942 & 0.940 & 0.937 & 0.942 & 0.943 & 0.941 & 0.941 \\
      & 2 & 0.925 & 0.925 & 0.925 & 0.927 & 0.933 & 0.934 & 0.928 \\
    \hline
  \end{tabular}
\end{table}

To further investigate the effectiveness of property-aware latent
representation learning, we additionally evaluate DP-VAE and DP-CVAE using the
same fixed encoder variance as CDP-VAE, corresponding to an encoder entropy of
60 nats per molecule.
Tables~\ref{tbl:h60-mae}--\ref{tbl:h60-kl} summarize the resulting MAEs, FCDs,
and KL scores, respectively. The corresponding results for CDP-VAE are
reported in Tables~\ref{tbl:mae}--\ref{tbl:kl} of the main text.

\begin{table}[H]
  \caption{Generation accuracy of DP-VAE and DP-CVAE under a fixed encoder
    variance corresponding to an encoder entropy of 60 nats per molecule,
    measured by the MAE in the units of each property. The last column reports
    the nMean MAE defined in Eq.~\eqref{eqn:nmean} of the main text. Lower is
    better.}
  \label{tbl:h60-mae}
  \centering
  \begin{tabular}{lcrrrrrrr}
    \hline
    \multirow{2}{*}{Model} & \multirow{2}{*}{$\gamma$}
      & \multicolumn{6}{c}{Molecular property}
      & \multirow{2}{*}{nMean} \\
    & & logP & QED & BACE1 & EGFR & logD & log\,S & \\
    \hline
    DP-VAE  & 1
      & 0.671 & 0.074 & 1.019 & 0.516 & 0.908 & 0.516 & 0.636 \\
    DP-VAE  & 2
      & 0.613 & 0.068 & 0.895 & 0.463 & 0.777 & 0.455 & 0.566 \\
    DP-CVAE & ---
      & 1.455 & 0.140 & 1.466 & 0.667 & 1.714 & 0.940 & 1.069 \\
    \hline
  \end{tabular}
\end{table}

\begin{table}[H]
  \caption{Fr\'{e}chet ChemNet Distance between the generated molecules and
    the test set for DP-VAE and DP-CVAE under a fixed encoder variance
    corresponding to an encoder entropy of 60 nats per molecule. The last
    column is the mean over the six properties. Lower is better.}
  \label{tbl:h60-fcd}
  \centering
  \begin{tabular}{lcrrrrrrr}
    \hline
    \multirow{2}{*}{Model} & \multirow{2}{*}{$\gamma$}
      & \multicolumn{6}{c}{Molecular property}
      & \multirow{2}{*}{Mean} \\
    & & logP & QED & BACE1 & EGFR & logD & log\,S & \\
    \hline
    DP-VAE  & 1
      & 0.475 & 0.496 & 0.532 & 0.515 & 0.517 & 0.496 & 0.505 \\
    DP-VAE  & 2
      & 0.561 & 0.598 & 0.624 & 0.595 & 0.563 & 0.564 & 0.584 \\
    DP-CVAE & ---
      & 0.600 & 0.525 & 0.511 & 0.502 & 0.501 & 0.534 & 0.529 \\
    \hline
  \end{tabular}
\end{table}

\begin{table}[H]
  \caption{KL score of the generated molecules against the test set for
    DP-VAE and DP-CVAE under a fixed encoder variance corresponding to an
    encoder entropy of 60 nats per molecule. The last column is the mean over
    the six properties. Higher is better.}
  \label{tbl:h60-kl}
  \centering
  \begin{tabular}{lcrrrrrrr}
    \hline
    \multirow{2}{*}{Model} & \multirow{2}{*}{$\gamma$}
      & \multicolumn{6}{c}{Molecular property}
      & \multirow{2}{*}{Mean} \\
    & & logP & QED & BACE1 & EGFR & logD & log\,S & \\
    \hline
    DP-VAE  & 1
      & 0.9473 & 0.9464 & 0.9442 & 0.9418 & 0.9395 & 0.9449 & 0.9440 \\
    DP-VAE  & 2
      & 0.9436 & 0.9370 & 0.9290 & 0.9309 & 0.9377 & 0.9403 & 0.9364 \\
    DP-CVAE & ---
      & 0.9344 & 0.9370 & 0.9433 & 0.9440 & 0.9380 & 0.9358 & 0.9388 \\
    \hline
  \end{tabular}
\end{table}

\section{Completion, Uniqueness, and Novelty}
\label{app:quality}

Since the molecular hypergraph grammar ensures that complete derivations
satisfy chemical valence constraints, we report the completion rate instead of
the conventional validity metric. The completion rate is defined as the
fraction of sampled production rule sequences that complete a derivation
within the maximum decoding length of 32 tokens. Incomplete derivations are
discarded. Uniqueness and novelty are defined as the fractions of successfully
generated molecules that are distinct and absent from the training set,
respectively. Table~\ref{tbl:quality} summarizes these metrics averaged across
the six target properties for each model.

\begin{table}[H]
  \caption{Completion rate, uniqueness, and novelty of the generated
    molecules, averaged across the six target properties. Arrows indicate the
    direction of better performance.}
  \label{tbl:quality}
  \centering
  \begin{tabular}{lcrrr}
    \hline
    Model & $\gamma$ & Completion ($\uparrow$) & Uniqueness ($\uparrow$)
      & Novelty ($\uparrow$) \\
    \hline
    CVAE                         & --- & 0.9999 & 0.9985 & 1.0000 \\
    DP-CVAE                      & --- & 0.9989 & 0.9974 & 0.9999 \\
    LDM                          & 1   & 0.9989 & 0.9925 & 0.9999 \\
    LDM                          & 2   & 0.9986 & 0.9923 & 0.9999 \\
    DP-VAE                       & 1   & 0.9986 & 0.9976 & 0.9999 \\
    DP-VAE                       & 2   & 0.9982 & 0.9974 & 0.9999 \\
    \hline
    CDP-VAE                      & 1   & 0.9994 & 0.9982 & 0.9999 \\
    CDP-VAE                      & 2   & 0.9988 & 0.9977 & 0.9999 \\
    \hline
  \end{tabular}
\end{table}

\end{document}